\documentclass{article}

\PassOptionsToPackage{numbers, compress}{natbib}

\usepackage[preprint]{neurips_2026}

\usepackage[utf8]{inputenc} 
\usepackage[T1]{fontenc}    
\usepackage{hyperref}       
\usepackage{url}            
\usepackage{booktabs}       
\usepackage{amsfonts}       
\usepackage{nicefrac}       
\usepackage{microtype}      
\usepackage{xcolor}         

\usepackage{microtype}
\usepackage{graphicx}
\usepackage{subfigure}
\usepackage{booktabs} 

\usepackage{hyperref}

\usepackage{algorithm}
\usepackage{algorithmic}

\usepackage{amsmath}
\usepackage{amssymb}
\usepackage{mathtools}
\usepackage{amsthm}
\usepackage{thmtools}
\makeatletter
\@ifundefined{newcounteralias}{}{%
  \renewcommand\thmt@autorefsetup{%
    \@xa\def\csname\thmt@envname autorefname\@xa\endcsname\@xa{\thmt@thmname}%
  }%
}
\makeatother
\usepackage{stmaryrd}
\usepackage{turnstile}
\usepackage{bm} 
\usepackage{xcolor}
\usepackage[capitalize,noabbrev]{cleveref}
\crefname{conjecture}{Conjecture}{Conjectures}
\Crefname{conjecture}{Conjecture}{Conjectures}

 \iffalse
\newcommand{\tom}[1]{\textcolor{red}{[Tommaso: #1]}}
\newcommand{\gleb}[1]{\textcolor{red}{[Gleb: #1]}}
\newcommand{\walt}[1]{\textcolor{orange}{[Walt: #1]}}
 \else
 \newcommand{\tom}[1]{}
 \newcommand{\gleb}[1]{}
 \newcommand{\walt}[1]{}
 \fi

\theoremstyle{plain}
\newtheorem{theorem}{Theorem}[section]

\newtheorem{lemma}[theorem]{Lemma}

\theoremstyle{definition}
\newtheorem{definition}[theorem]{Definition}

\theoremstyle{remark}

\newtheorem*{theorem*}{Theorem}
\newtheorem*{lemma*}{Lemma}

\newtheorem*{fact*}{Fact}
\newtheorem*{proposition*}{Proposition}
\newtheorem*{corollary*}{Corollary}

\newtheorem*{hypothesis*}{Hypothesis}
\newtheorem{conjecture}[theorem]{Conjecture}
\newtheorem*{conjecture*}{Conjecture}
\theoremstyle{definition}
\newtheorem*{definition*}{Definition}

\newtheorem*{construction*}{Construction}

\newtheorem*{example*}{Example}

\newtheorem*{question*}{Question}
\newtheorem*{assumption*}{Assumption}

\newtheorem*{problem*}{Problem}

\newtheorem*{model*}{Model}
\theoremstyle{remark}

\newtheorem*{claim*}{Claim}
\newtheorem*{remark*}{Remark}

\newtheorem*{observation*}{Observation}

\usepackage[textsize=tiny]{todonotes}

\usepackage{boxedminipage}

\newcommand{\paren}[1]{(#1)}
\newcommand{\Paren}[1]{\left(#1\right)}

\newcommand{\brac}[1]{[#1]}
\newcommand{\Brac}[1]{\left[#1\right]}

\newcommand{\abs}[1]{\lvert#1\rvert}

\newcommand{\card}[1]{\lvert#1\rvert}
\newcommand{\Card}[1]{\left\lvert#1\right\rvert}

\newcommand{\set}[1]{\{#1\}}
\newcommand{\Set}[1]{\left\{#1\right\}}

\newcommand{\norm}[1]{\lVert#1\rVert}
\newcommand{\Norm}[1]{\left\lVert#1\right\rVert}

\newcommand{\Normt}[1]{\Norm{#1}_2}

\newcommand{\normn}[1]{\norm{#1}_*}
\newcommand{\Normn}[1]{\Norm{#1}_*}

\newcommand{\Normm}[1]{\Norm{#1}_\textnormal{max}}

\newcommand{\normsp}[1]{\norm{#1}_{\textnormal{S}_p}}
\newcommand{\Normsp}[1]{\Norm{#1}_{\textnormal{S}_p}}

\newcommand{\iprod}[1]{\langle#1\rangle}

\newcommand{\Esymb}{\mathbb{E}}
\newcommand{\Psymb}{\mathbb{P}}

\DeclareMathOperator*{\E}{\Esymb}

\DeclareMathOperator*{\ProbOp}{\Psymb}
\renewcommand{\Pr}{\ProbOp}

\newcommand\bdot\bullet

\DeclareMathOperator{\Tr}{Tr}

\DeclareMathOperator{\dist}{dist}

\newcommand{\N}{\mathbb N}
\newcommand{\R}{\mathbb R}

\newcommand{\cA}{\mathcal A}
\newcommand{\cB}{\mathcal B}

\newcommand{\cM}{\mathcal M}
\newcommand{\cN}{\mathcal N}
\newcommand{\cO}{\mathcal O}

\newcommand{\cS}{\mathcal S}

\newcommand{\cV}{\mathcal V}

\newcommand{\cX}{\mathcal X}

\newcommand{\bbP}{\mathbb P}

\renewcommand{\leq}{\leqslant}
\renewcommand{\le}{\leqslant}
\renewcommand{\geq}{\geqslant}
\renewcommand{\ge}{\geqslant}
\let\epsilon=\varepsilon

\newcommand{\e}{\epsilon}
\newcommand{\eps}{\epsilon}

\allowdisplaybreaks
\newcommand*{\Id}{\mathrm{Id}}

\newcommand*{\normop}[1]{\norm{#1}_{\mathrm{op}}}

\newcommand*{\normf}[1]{\norm{#1}_{\mathrm{F}}}
\newcommand*{\Normf}[1]{\Norm{#1}_{\mathrm{F}}}

\newcommand{\simiid}{\mathrel{\overset{\mathrm{iid}}{\sim}}}

\title{Settling Pure Differentially Private Covariance Estimation\gleb{REMOVE COMMENTS}}

\author{%
  Tommaso d'Orsi%
  \thanks{Tommaso d'Orsi and Gleb Novikov contributed equally to this work.}%
  \;\,\thanks{This author's contribution to the work was completed while at Bocconi University.} \\
  Google Research\\
  New York, NY \\
  \texttt{dorsit@google.com} \\
  \And
  Gleb Novikov\footnotemark[1] \\
  Lucerne School of Computer Science \\
  and Information Technology\\
  Switzerland \\
  \texttt{gleb.novikov@hslu.ch} \\
  \And
  Walter McKelvie \\
  Harvard University\\
  Cambridge, MA \\
  \texttt{wmckelvie@fas.harvard.edu} \\
}

\begin{document}

\maketitle

\begin{abstract}
We study the problem of $d$-dimensional covariance matrix release under \textit{pure} differential privacy with error measured in Schatten-$p$ norms, where $p\in [1,\infty].$
We identify two meaningful sample-size regimes with qualitatively different behavior, and give a single efficient algorithm together with matching information-theoretic lower bounds throughout.
In the \emph{large-sample} regime $n \gtrsim d^{2}/\varepsilon$, we show that the simple $K$-norm mechanism analyzed by \cite{d2026purely} is simultaneously optimal for all Schatten norms $p\in[1,\infty]$, yielding sharp rates from nuclear to spectral norm. In the \emph{moderate-sample} regime $d/\varepsilon \lesssim n \lesssim d^{2}/\varepsilon$, the problem remains non-trivially solvable, but the $K$-norm mechanism becomes suboptimal. We then design a single improved, efficient, $\varepsilon$-differentially private estimator based on the perturb-and-project framework; this estimator is optimal in all regimes and simultaneously for all Schatten norms. Prior to this work, improvements over the $K$-norm mechanism in this regime were only known for Frobenius loss \cite{nikolov2023private}.
A key feature of the moderate-sample regime is an inherent dependency of the error on the nuclear norm of the input, first observed by \cite{dong2022differentially} and further investigated by \cite{d2026purely}. Our mechanism captures this dependence uniformly over $p$, and our lower bounds show it to be unavoidable, establishing optimal rates in all regimes, including the correct dependence on $\|\Sigma\|_*$.
Our results extend and are optimal for the more general problem of privately releasing arbitrary matrices under nuclear-norm adjacency. Finally, our lower-bound techniques further generalize to higher-order tensors, establishing similar limitations for higher-order moment estimation under pure differential privacy. 
\end{abstract}

\section{Introduction}\label{sec:introduction}
Covariance release is a basic primitive in private data analysis. Given data
points $x_1,\ldots,x_n\in B_2^d$, the non-centered covariance
\[
    \Sigma=\frac1n\sum_{i=1}^n x_ix_i^\top
\]
captures the second-order structure of the data and is used throughout
statistics and machine learning. When the data are sensitive, one would like to
release an accurate surrogate for $\Sigma$ while satisfying differential
privacy.

We study covariance release under pure differential privacy. Recall that a pair
of datasets $X,X'\subseteq\mathbb R^d$ is called \emph{adjacent} if they differ
in at most one element. A randomized algorithm $\mathcal A$ is
\emph{$\varepsilon$-differentially private} if, for every adjacent pair
$X,X'$ and every measurable event $S$ in the range of $\mathcal A$,
\[
    \Pr(\mathcal A(X)\in S)
    \le
    e^\varepsilon \Pr(\mathcal A(X')\in S).
\]
Due to the difficulty in designing purely differentially private algorithms, at times this inequality is relaxed by introducing an additive term $\delta>0$; this setting is called approximate differential privacy, the algorithm is then said to be $(\eps,\delta)$-differentially private. Approximate differential privacy is known to provide significantly weaker data protections (see the discussion in \cite{nikolov2023private}). For instance, the accuracy guarantees of covariance estimation are known to diverge greatly under the two definitions: when the error is measured in Frobenius norm, there exist $(\eps,\delta)$-differentially private algorithms achieving accuracy $\Normf{\Sigma-\hat{\Sigma}}\leq O\Paren{\sqrt{\log(1/\delta)/\eps}}\cdot \min\Set{d/n,d^{1/4}/\sqrt{\eps n}};$ in contrast, under pure privacy, no algorithm can achieve accuracy $\min\Set{d^{3/2}/\eps n,\sqrt{d/\eps n}}$ in general \cite{kasiviswanathan2010price, hardt2010geometry,nikolov2013geometry, dwork2015efficient, nikolov2023private}.

For covariance estimation under pure privacy, the state-of-the-art guarantees are \cite{nikolov2023private,d2026purely}. \cite{nikolov2023private} introduced a mechanism whose mean-squared Frobenius error matches the lower bounds up to constant factors. \cite{d2026purely} introduced a different algorithm, based on the $K$-norm mechanism, to bound the error in each Schatten $p$-norm:
\begin{align}
    &\Normsp{\Sigma-\hat{\Sigma}}\leq O\Paren{\frac{d^{1+1/p}}{\e n}}\label{eq:state-of-the-art-schatten-norm}.
\end{align}
In the large-sample regime $n \gtrsim d^2/\e$, if $p\geq 2,$ \cref{eq:state-of-the-art-schatten-norm} is also tight due to the aforementioned lower bound as
\begin{align*}
    \Normsp{\Sigma-\hat{\Sigma}}\geq d^{1/p-1/2}\Normf{\Sigma-\hat{\Sigma}}
    \geq \Omega\Paren{\frac{d^{1+1/p}}{\eps n}}.
\end{align*}
This leaves a gap precisely in the regimes where covariance release is most
sensitive to the geometry of the instance. The bound
\cref{eq:state-of-the-art-schatten-norm} is worst-case: it does not use the
possibility that the covariance itself may have small nuclear norm. This
quantity is the natural size parameter in the pure-DP geometry, since changing
one data point changes the covariance by nuclear norm at most $2/n$. Indeed,
\cite{dong2022differentially} and \cite{d2026purely} showed that, for
Frobenius error, small $\normn{\Sigma}$ allows improved accuracy. However, it
was left open whether this phenomenon extends to other Schatten norms, and what
the correct dependence on $\normn{\Sigma}$ should be.

There was a second, independent gap. Even when $\normn{\Sigma}\ge \Omega(1)$,
the known Schatten-$p$ upper bound was matched by lower bounds only in the
large-sample regime $n\gtrsim d^2/\varepsilon$, and only for $p\ge 2$. Thus,
before this work, even the worst-case optimality of the $K$-norm mechanism was
not known for $p<2$, and no tight characterization was available in the
intermediate regime.

We give the complete answer.  We design a single efficient perturb-and-project
mechanism, independent of \(p\), whose output simultaneously has, for
every \(p\in[1,\infty]\), the Schatten-\(p\) error
\[
O(1)\cdot
\min\left\{
\frac{d^{1+1/p}}{\varepsilon n},
\left(\frac{d}{\varepsilon n}\right)^{1-1/p}\normn{\Sigma}^{1/p},
\normn{\Sigma}
\right\}.
\]
We also prove a matching lower bound for covariance release. Hence the rate is
optimal, up to universal constants, for every Schatten norm and in every
parameter regime. In particular, the dependence on $\normn{\Sigma}$ is not an
artifact of the algorithm, but the correct instance-dependent behavior of the
problem.

Our lower-bound argument is robust enough to go beyond matrices. We extend it
to higher-order empirical moment tensors
\[
T_q(X)=\frac1n\sum_{i=1}^n x_i^{\otimes q},
\]
obtaining lower bounds in the projective, Frobenius, and injective tensor
norms. For $q=2$, these recover the matrix lower bounds for
$p\in\{1,2,\infty\}$.

\subsection{Results}\label{sec:results}
We first formulate our upper bound for a slightly more general problem: releasing
an arbitrary matrix of nuclear norm at most one under nuclear-norm adjacency.
\begin{definition}[Nuclear Norm Adjacency]\label{def:nuclear-norm-adjacency}
Let $n > 0$, $d\in \N$. 
We call $d\times d$ matrices $\Sigma, \Sigma'$ \emph{adjacent with parameter $2/n$} with respect to the nuclear norm if
\[
\normn{\Sigma - \Sigma'}\le \tfrac{2}{n}\,.
\]
\end{definition}
This notion is consistent with covariance release from data in the Euclidean
unit ball: adjacent datasets induce covariance matrices at nuclear-norm distance
at most \(2/n\). It also makes the small-\(\normn{\Sigma}\) regime natural,
because both the feasible set and the privacy geometry are nuclear-norm based.

Our first result is an efficient algorithm that, given a matrix as input, releases
a differentially private replica with optimal guarantees simultaneously for all
Schatten norms.
\begin{theorem}[Upper bound]\label{thm:upper-bound}
    Let $\eps>0$.
    There exists an $\eps$-differentially private polynomial-time algorithm that, on input $\eps,n >0,\Sigma\in \R^{d\times d}$ with $\normn{\Sigma}\leq 1$, outputs a $d$-by-$d$ matrix $\tilde{\Sigma}$ satisfying
    \begin{align*}
        \normsp{\tilde \Sigma - \Sigma} \le 
        O(1)\cdot 
        \min\Set{
\frac{d^{\,1+1/p}}{\varepsilon n},
\;\;  \Paren{\frac{d}{\varepsilon n}}^{1-1/p} \cdot {\normn{\Sigma}}^{1/p},
\;\;  \normn{\Sigma}}
    \end{align*}
    with probability at least $1-2^{-\Omega(d)}$
    simultaneously for all \(p\in[1,\infty]\).
\end{theorem}
A perhaps surprising feature of \cref{thm:upper-bound} is that the algorithm is
not tailored to \(p\). The same perturb-and-project mechanism, based on
soft-thresholding the singular values of a nuclear-Laplace perturbation, achieves
the optimal rate throughout the entire Schatten scale. In particular, the
dependence on \(p\) appears only in the analysis.

The three terms in \cref{thm:upper-bound}  have a simple interpretation. The parameter \(\rho=\varepsilon n\normn{\Sigma}/2\) is a dimensionless
signal-to-privacy ratio: it measures the nuclear-norm distance from \(\Sigma\)
to \(0\) in units of the privacy scale \(2/(\varepsilon n)\). Rewriting the three terms using $\rho$, one
sees that the minimum is attained by term
\(\normn{\Sigma}\) for \(\rho\lesssim d\), by the intermediate term for
\(d\lesssim\rho\lesssim d^2\), and by $\frac{d^{\,1+1/p}}{\varepsilon n}$ for
\(\rho\gtrsim d^2\).


For \(p=2\), \cref{thm:upper-bound} recovers the Frobenius guarantees of
\cite{d2026purely}, with the minor improvement that the algorithm outputs zero
in the very small-signal regime. For general \(p\), it answers the question
raised in \cite{d2026purely}: the small-\(\normn{\Sigma}\) phenomenon extends
beyond Frobenius norm, but its form depends on \(p\). In particular, for
\(p=1\) and \(p=\infty\), there is no nontrivial intermediate dependence on
\(\normn{\Sigma}\) beyond the baseline zero-estimator term.

Our second result complements  \cref{thm:upper-bound} by proving that its guarantees are optimal in \textit{every} regime. In particular, this contrasts with the conjecture of \cite{d2026purely}, which extrapolated from the Frobenius case and predicted a nontrivial $\normn{\Sigma}$-dependence in the regime $d \lesssim \rho \lesssim d^2$.

\begin{theorem}[Lower Bound]\label{thm:lower-bound}
Let $n,d\in \N$, $p\in[1,\infty]$, $\varepsilon \in(0,1]$, $\tau \in [0,1]$.
Let $\cM$ be an $\eps$-differentially private mechanism that, on input dataset $X=(x_1,\dots,x_n)\subseteq \mathbb R^d$ with $\|x_i\|_2\le 1,$ outputs a matrix $\cM(X) \in \R^{d\times d}$. 

There exists a dataset  $X=(x_1,\dots,x_n)\subseteq \mathbb R^d$ with $\|x_i\|_2\le 1$
whose covariance
$\Sigma(X)\ :=\ \frac1n\sum_{i=1}^n x_i x_i^\top$
satisfies
$\normn{\Sigma(X)}\le \tau$,
such that with probability at least $0.9$,
\begin{align*}
    \normsp{\cM(X)-\Sigma(X)}
    \ge c\cdot
    \min\left\{
    \frac{d^{1+1/p}}{\varepsilon n},
      \Paren{\frac{d}{\varepsilon n}}^{1-1/p} \cdot \tau^{1/p},
      \tau\right\},
\end{align*}
where $c>0$ is an absolute constant (independent of $n,d,p,\varepsilon, \tau, \cM, X$).
\end{theorem}
This lower bound shows that the guarantees of \cref{thm:upper-bound} are tight up to constants, and this tightness already holds for the  special case of private covariance release. Even for Frobenius error ($p=2$), it improves over previously known lower bounds, which did not capture the dependence on $\normn{\Sigma}$ and were tight only when $\normn{\Sigma}\ge \Omega(1)$. Moreover, the lower bound is new even if one ignores the $\normn{\Sigma}$-dependence altogether. In particular, prior to this work, in the regime $\rho \gtrsim d^2$, it was unknown whether the $K$-norm mechanism of \cite{d2026purely} was optimal for $p<2$; our lower bound answers this question affirmatively.

Finally, note that the constraint $\normn{\Sigma(X)} \le \tau$ is essential: it guarantees that the hard instances can have arbitrarily small nuclear norm. Without this constraint, the lower bound could a priori be witnessed only by instances with $\normn{\Sigma(X)} \gtrsim 1$, and would therefore not certify the optimal dependence of \cref{thm:upper-bound} on $\normn{\Sigma(X)}$.
Together, our matching upper and lower bounds settle the problem.  In \cref{section:future-work}, we discuss several directions for future work.

\subsection{Tensor Release and Higher-Order Moment Estimation}\label{sec:results-tensors}
Our third result concerns the natural higher-order analogue of covariance release: privately releasing empirical moment tensors. Throughout this section, the tensor order $q\ge 2$ is fixed, and constants may depend on $q$. We give a more complete treatment in \cref{sec:lower-bound-higher-moments}.

\begin{definition}[Tensor space and empirical moment tensor]
    Let $q \ge 2$. We denote by $\operatorname{Sym}^q(\mathbb R^d)$ the space of
    order-$q$ symmetric tensors over $\mathbb R^d$. For a dataset
    $X=(x_1,\ldots,x_n)\in(\mathbb R^d)^n$ with $\|x_i\|_2\le 1$ for all $i\in[n]$,
     its empirical order-$q$ moment tensor is defined as
    \[
    T_q(X)
    :=
    \frac1n\sum_{i=1}^n x_i^{\otimes q}
    \in \operatorname{Sym}^q(\mathbb R^d).
    \]
\end{definition}
For $q=2$, this is exactly the empirical covariance matrix considered above.
For $q>2$, the tensor $T_q(X)$ captures higher-order correlations in the data.

While there is no single canonical tensor analogue of the Schatten norms for general $p$. We may naturally define the tensor Frobenius norm $\normf{\cdot}$ as the squared root of the the sum of the squared entries.
Furthermore for $p=\infty$, the injective tensor norm is the natural generalization of the operator norm to $T\in(\mathbb R^d)^{\otimes q}:$\footnote{Note that by Banach's theorem for symmetric tensors, if
$T\in\operatorname{Sym}^q(\mathbb R^d)$, then equivalently
$\norm{T}
=
\sup_{\|u\|_2\le 1}
\left|
\left\langle T,u^{\otimes q}\right\rangle
\right|.$}
\[
    \norm{T}
    :=
    \sup_{\|u_1\|_2,\ldots,\|u_q\|_2\le 1}
    \left|
    \left\langle T,u_1\otimes\cdots\otimes u_q\right\rangle
    \right|.
\]
Its dual norm, the projective tensor norm, plays the role of the nuclear norm; in particular, it gives the natural tensor-level adjacency relation.

\begin{definition}[Projective tensor adjacency]\label{def:projective-tensor-adjacency}
Let $n>0,d,q\in\N$, we call two tensors
$T,T'\in\operatorname{Sym}^q(\mathbb R^d)$ adjacent with parameter $2/n$ with respect to the projective norm if
\[
    \normn{T-T'}\le \tfrac{2}{n}.
\]
\end{definition}
Note that, as in the matrix case, \cref{def:projective-tensor-adjacency} captures the natural dataset privacy notion in which adjacent sets differ in at most one coordinate.
We use these norms here as our error measures in the following lower bound.

\begin{theorem}[Lower Bound for Tensor Release]\label{thm:main-lower-bound-tensors}
Fix an integer $q\ge 2$. Let $n,d\in \N$, $\varepsilon \in(0,1]$, and $\tau \in [0,1]$. Let $\cM$ be an $\varepsilon$-differentially private mechanism that, on input a dataset $X=(x_1,\dots,x_n)\subseteq \mathbb R^d$ with $\|x_i\|_2\le 1$, outputs an order-$q$ tensor $\cM(X)\in (\mathbb R^d)^{\otimes q}.$
Then, each of the following inequalities is satisfied by a (possibly different) dataset $X=(x_1,\dots,x_n)\subseteq \mathbb R^d$ with $\|x_i\|_2\le 1$ and $\normn{T_q(X)}\le \tau,$ with probability at least $0.9$ over the randomness of $\cM:$
\begin{enumerate}
    \item $\normn{\cM(X)-T_q(X)}\ge c_q\cdot \min\left\{\frac{d^q}{\varepsilon n},\tau \right\},$

    \item $\normf{\cM(X)-T_q(X)}\ge c_q\cdot \min\left\{\frac{d^{(q+1)/2}}{\varepsilon n},\left(\frac{d}{\varepsilon n}\right)^{1/2}\cdot \tau^{1/2},\tau\right\},$

    \item $\norm{\cM(X)-T_q(X)}\ge c_q\cdot\min\left\{\frac{d}{\varepsilon n},\tau\right\}.$
\end{enumerate}
Here $c_q>0$ depends only on the tensor order $q$ and is independent of
$n,d,\varepsilon,\tau,\cM,X$. 
\end{theorem}
\cref{thm:main-lower-bound-tensors} recovers \cref{thm:lower-bound} for $q=2$ and $p\in\set{1,2,\infty}$ and naturally generalizes it to higher order $q>2.$

Unfortunately, a matching algorithmic result remains open. The natural candidate
is still a perturb-and-project mechanism: add projective-Laplace noise, and then
project the perturbed tensor back to a suitable projective-norm ball, with the
projection chosen according to the target error norm. The privacy
analysis is the same as for matrices, since changing one data point changes $T_q(X)$ by
projective norm at most $2/n$.

Remarkably, the utility guarantees would follow from a purely geometric conjecture. Let $U$ be uniformly
distributed in the projective unit ball in
$\operatorname{Sym}^q(\mathbb R^d)$. The conjecte is the following (the best possible) bound on the expected injective norm of $U$:
\[
    \mathbb E_U\norm{U}\le O_q(d^{1-q}).
\]

\subsection{Related work}\label{section:related-work}

There has been a long line of work on privately answering all queries in a class of counting queries (i.e., given a set of predicates on data, estimating the fraction of samples that satisfy each predicate), starting with \cite{blr-smalldb}. The reader is referred to  \cite{nikolov2023private} for a survey on the state-of-the-art in private query release under both $\ell_\infty$ and $\ell_2$ error, and under both pure and approximate differential privacy.

While private query release admits arbitrary query families, $k$-way marginals are of particular interest and have motivated influential works such as \cite{dwork2015efficient}. Despite being particularly close to our setting, there are two notable differences: first, $k$-way marginals query release requires accurate covariance estimation only for input data on the boolean hypercube; in contrast, an estimator in our setting must work for arbitrary $x$ in the unit $\ell_2$ ball. Second, the private query release literature typically requires accuracy to be measured either in element-wise $\ell_2$ or $\ell_\infty$.\footnote{If left unspecified, especially in older papers, the accuracy guarantee is usually $\ell_\infty$. One must also be careful to account for rescaling, as many papers use root-mean-square error rather than $\ell_2$ error.} While their $\ell_2$ accuracy corresponds exactly to the case $p=2$, their $\ell_\infty$ guarantee is strictly weaker than our $p=\infty$ accuracy guarantee.

The packing lower bounds for private query release in pure DP (for example, the lower bounds of \cite{de-lower-bounds-dp}) are not immediately applicable to covariance estimation, since the hard query instances are not $2$ (or $k$)-way marginal queries. However, existing results  yield lower bounds for the qualitatively different setting of approximate differential privacy: here, \cite{hardt2010multiplicative} and \cite{fingerprinting-codes-approx-dp} give matching upper and lower bounds for $k$-way marginal queries (Table 7.5 of \cite{vadhan-complexity-of-dp} gives a comparison of some known statistical and computational upper and lower bounds for $k$-way marginal estimation, all to $\ell_\infty$ error). 
\subsection*{Organization}
The rest of the paper is organized as follows. 
We provide a technical overview in \cref{section:techniques}. \cref{thm:upper-bound} and \cref{thm:lower-bound} are proved in \cref{sec:upper-bound} and \cref{sec:lower-bound}, respectively. The results in \cref{sec:results-tensors} are proved in \cref{sec:lower-bound-higher-moments}. Future directions are discussed in \cref{section:future-work}. \cref{section:background} contains additional background that fleshes out the exposition.

\subsection*{Notation}
We introduce here additional notation used throughout the paper.
We hide absolute constant multiplicative factors using the standard notation $O(\cdot)\,, \Omega(\cdot)\,, \Theta(\cdot), \lesssim, \gtrsim$.
We denote by $\Norm{M}$ the spectral norm of $M$, by $\Normn{M}$ its nuclear norm, by $\Normf{M}$ its Frobenius norm, and by $\Normm{X}$ the largest absolute value of any of its entries. 
We denote by $N\Paren{0, \sigma^2}^{m\times k}$ the distribution over Gaussian matrices with $m\times k$ independent entries with standard deviation $ \sigma$.
For a matrix $X\in \R^{d\times d}$, we denote by $\sigma_1(X) \ge \sigma_2(X) \ge \ldots \ge \sigma_d(X)$ its singular values.
We denote by $\cB_2^d(r)$ the $d$-dimensional  closed Euclidean ball of radius $r$ centered at $0$, and by $\cB_*^{d\times d}(r)$ the $d\times d$-dimensional  closed nuclear norm ball of radius $r$ centered at zero. 
\section{Techniques}\label{section:techniques}
We present here the main ideas behind our results.

\paragraph{The algorithm.}
Our starting point is the \emph{perturb-and-project} paradigm, which has been
implicitly used in many prior works on privacy, and has been explicitly studied
in \cite{cohen2024perturb}, among others. Its central idea is simple: first
perturb the data to privatize it, and then project the perturbed object onto a
suitable set in order to reduce the error. While this paradigm has mostly been
used in approximate privacy settings, and is particularly well-suited to
Gaussian perturbations, it can also be combined with other perturbations,
making it applicable, in principle, to pure privacy settings.\footnote{For
example, \cite{talwar2014private, cohen2024perturb} used Gaussian complexity of
the set onto which the data is projected to bound the error.}

In the context of purely private covariance estimation, \cite{d2026purely} used
the \emph{nuclear Laplace perturbation mechanism} as the perturbation step, and
then projected the perturbed matrix onto a nuclear-norm ball. This yields
state-of-the-art accuracy guarantees for estimation in Frobenius norm.

At first glance, this projection step seems inherently Frobenius-specific.
Indeed, the usual projection onto a convex set is defined by minimizing
Frobenius distance, and the standard geometric facts behind projection
arguments are Euclidean space phenomena. For a different Schatten norm, one would normally
expect a different metric projection, and hence potentially a different
algorithm for each value of \(p\).

The crucial observation is that the nuclear-norm ball is special. Its
Frobenius projection has an explicit form: it is obtained by soft-thresholding
the singular values. Namely, if
\(\hat\Sigma=U\operatorname{diag}(s_i)V^\top\), then the projected matrix is
\(U\operatorname{diag}((s_i-\lambda)_+)V^\top\). The reason this formula is not
Frobenius-specific is that the projection problem can be reduced to a problem
only about singular values. For any candidate matrix \(X\), Mirsky's inequality
lower bounds the Schatten-\(p\) error by the \(\ell_p\)-distance between the
singular values of \(X\) and those of \(\hat\Sigma\). This lower bound is
attained by choosing \(X\) with the same singular vectors as \(\hat\Sigma\).
Thus the matrix projection problem becomes the vector problem of choosing
nonnegative singular values \(x_i\) with \(\sum_i x_i\le r\) so as to minimize
\(\sum_i |s_i-x_i|^p\).

The \(p\)-independence comes from the structure of this vector problem. In the
active case, one never chooses \(x_i>s_i\), and the constraint
\(\sum_i x_i=r\) is tight. Therefore the objective is
\(\sum_i (s_i-x_i)^p\). The first-order conditions then force all positive
coordinates to have the same residual \(s_i-x_i\): changing mass from one
positive coordinate to another would otherwise decrease the objective. Hence
there is a common threshold \(\lambda\) such that \(x_i=s_i-\lambda\) whenever
this is positive, and \(x_i=0\) otherwise. Equivalently,
\(x_i=(s_i-\lambda)_+\). The value of \(\lambda\) is determined only by the
constraint \(\sum_i(s_i-\lambda)_+=r\), not by \(p\).
Thus, as we prove formally in \cref{sec:upper-bound}, the canonical
soft-thresholded point is a Schatten-\(p\) minimizer over the nuclear-norm ball
for every \(p\in[1,\infty]\). For \(p=1\) and \(p=\infty\), the minimizer need
not be unique, but the soft-thresholded point is still a valid canonical
choice.

With this observation in mind, our plan is to use a single perturb-and-project
algorithm, independent of \(p\). The algorithm perturbs the covariance matrix
using nuclear Laplace noise, privately estimates the relevant nuclear scale,
and then projects the noisy matrix onto a nuclear-norm ball of the appropriate
radius. The dependence on \(p\) enters only in the analysis, not in the
algorithm itself.

\begin{algorithm}[ht]
\caption{Optimal Private Matrix Release}
\label{algorithm:covariance-estimation-schatten-norm}
\begin{algorithmic}
\STATE {\bfseries Input:} $\eps \in (0,1], n > 0$, matrix $\Sigma\in \R^{d \times d}$ such that $\normn{\Sigma}\le 1$.
\STATE {\bfseries Output:} $\tilde \Sigma \in \mathbb R^{d \times d}$
\STATE{Draw a $d\times d$ matrix $Z$ from the law $p(Z) \propto \exp(-\varepsilon n \normn{Z}/4)$}
\STATE{$\hat \Sigma \gets \Sigma + Z$}
\STATE{$\hat t \gets \normn{\Sigma} + \text{Lap}(4/\varepsilon n)$}
\IF{$\hat t \le \frac{100d}{\varepsilon n}$}
    \STATE Let $r=0$
\ELSE
    \STATE Let $r= \hat t + \frac{100d}{\e n}$
\ENDIF
\STATE $\tilde \Sigma \gets \mathop{\arg \min}_{X \in \cB_*^{d\times d}(r)} \normf{\hat \Sigma - X}$
\STATE {\bfseries Return:} $\tilde \Sigma$
\end{algorithmic}
\end{algorithm}

Pure differential privacy of this mechanism follows from the privacy guarantees
of the \(K\)-norm and Laplace mechanisms, together with composition and
post-processing. The polynomial time complexity of the algorithm is analyzed in
\cref{sec:upper-bound}.

We now describe the accuracy argument. The noisy scalar \(\hat t\) is used to
decide whether the true matrix is so small that it is better to output zero, or
whether one should project the perturbed matrix back to a nuclear-norm ball of
approximately the right radius. On the high-probability event that
\(|\hat t-\normn{\Sigma}|\le 10d/(\eps n)\), the zero-output branch can occur
only when \(\normn{\Sigma}=O(d/(\eps n))\). In this regime, returning zero
already gives the desired error, since \(\normsp{\Sigma}\le\normn{\Sigma}\).
The same argument also covers the transition regime, where
\(\normn{\Sigma}=\Theta(d/(\eps n))\).

The main regime is therefore the case where the algorithm uses a nonzero
projection radius. On the same high-probability event, this implies
\(\hat t>100d/(\eps n)\) and
\(\normn{\Sigma}\ge \hat t-10d/(\eps n)>90d/(\eps n)\). Moreover, the chosen
radius satisfies
\(r=\hat t+100d/(\eps n)=\normn{\Sigma}+(\hat t-\normn{\Sigma})+100d/(\eps n)
\ge \normn{\Sigma}+90d/(\eps n)\). Thus \(\Sigma\) is inside the
nuclear-norm ball \(\mathcal B_*^{d\times d}(r)\).

We first explain the spectral-norm estimate. Let
\(\hat\Sigma=U\operatorname{diag}(s_i)V^\top\) be an SVD of the perturbed
matrix. The projection is obtained by soft-thresholding:
\(\tilde\Sigma=U\operatorname{diag}((s_i-\lambda)_+)V^\top\). If the projection
is inactive, then \(\tilde\Sigma=\hat\Sigma=\Sigma+Z\), and therefore
\(\norm{\tilde\Sigma-\Sigma}=\norm{Z}\). The bound on this norm was studied in \cite{d2026purely} and we further extend their analysis to get the optimal failure probability 
 in \cref{thm:nuclear-mechanism-norm-bound}.

It remains to consider the active case, where the soft-thresholding level
\(\lambda\) is chosen so that \(\sum_i(s_i-\lambda)_+=r\). Since
\(r>\normn{\Sigma}\), this equality requires
\(\sum_i(s_i-\lambda)_+>\normn{\Sigma}\). On the other hand, Weyl's inequality
gives \(s_i\le \sigma_i(\Sigma)+\norm{Z}\) for every \(i\). Therefore, whenever
\(\lambda>\norm{Z}\), we have
\((s_i-\lambda)_+
\le (\sigma_i(\Sigma)+\norm{Z}-\lambda)_+
\le \sigma_i(\Sigma)\). Summing over \(i\), this would imply
\(\sum_i(s_i-\lambda)_+\le\normn{\Sigma}\). Hence the defining equality for
\(\lambda\) can hold only if \(\lambda\le\norm{Z}\).

The rest of the argument derives two endpoint estimates for
\(\tilde\Sigma-\Sigma\): a spectral-norm estimate controlled by the spectral
norm of the perturbation, and a nuclear-norm estimate controlled by the minimum
of the perturbation size and \(\|\Sigma\|_*\). The Schatten-\(p\) bounds then
follow by interpolation between these two endpoints.

The soft-thresholding step moves \(\hat\Sigma\) by spectral norm at most
\(\norm{Z}\). By the triangle inequality,
\(\norm{\tilde\Sigma-\Sigma}
\le \norm{\tilde\Sigma-\hat\Sigma}+\norm{\hat\Sigma-\Sigma}
\le 2\norm{Z}\). By the high-probability norm bound for the nuclear-Laplace
perturbation, \cref{thm:nuclear-mechanism-norm-bound}, we have
\(\norm{Z}\le O(d/(\eps n))\) with overwhelming probability. Hence
\(\norm{\tilde\Sigma-\Sigma}\le O(d/(\eps n))\).

We next use the same projection to obtain a nuclear-norm estimate. The
soft-thresholded point is a canonical Schatten-\(1\) minimizer over the
nuclear-norm ball. Since \(\Sigma\) is feasible for
\(\mathcal B_*^{d\times d}(r)\), the projection cannot be farther from
\(\hat\Sigma\) in nuclear norm than \(\Sigma\) is. Therefore
\(\normn{\hat\Sigma-\tilde\Sigma}\le\normn{\hat\Sigma-\Sigma}=\normn{Z}\). By
the triangle inequality, \(\normn{\tilde\Sigma-\Sigma}\le 2\normn{Z}\). Again
by \cref{thm:nuclear-mechanism-norm-bound}, \(\normn{Z}\le O(d^2/(\eps n))\)
with overwhelming probability.

There is also a deterministic nuclear-norm bound coming from the fact that
\(\tilde\Sigma\) lies in the nuclear-norm ball. Namely,
\(\normn{\tilde\Sigma-\Sigma}\le \normn{\tilde\Sigma}+\normn{\Sigma}
\le r+\normn{\Sigma}\). In the nonzero-radius regime,
\(r\le O(\normn{\Sigma})\) on the same high-probability event, so
\(\normn{\tilde\Sigma-\Sigma}\le O(\normn{\Sigma})\). Combining the two nuclear-norm estimates gives
\(\normn{\tilde\Sigma-\Sigma}\le O(1)\cdot
\min\{d^2/(\eps n),\normn{\Sigma}\}\) with overwhelming probability.

The Schatten-\(p\) guarantee now follows by interpolation. For
\(1<p<\infty\), one has
\(\normsp{\tilde\Sigma-\Sigma}^p
\le \norm{\tilde\Sigma-\Sigma}^{p-1}\normn{\tilde\Sigma-\Sigma}\). Plugging
in the spectral- and nuclear-norm estimates gives
\[
    \normsp{\tilde\Sigma-\Sigma}
    \le
    O(1)\cdot
    \min\left\{
        \frac{d^{1+1/p}}{\eps n},
        \left(\frac d{\eps n}\right)^{1-1/p}
        \normn{\Sigma}^{1/p}
    \right\}.
\]
In the nonzero-radius regime, one also has
\(\normn{\Sigma}\gtrsim d/(\eps n)\), so the second term is at most
\(O(\normn{\Sigma})\). The zero-output and transition regimes give the third
term directly.  Hence for all $1 < p < \infty$ we get the desired bound.
 The endpoint cases follow from the two endpoint estimates above:
\(p=1\) from the nuclear-norm bound and \(p=\infty\) from the spectral-norm
bound.

\paragraph{The lower bound.}
We describe next the main idea behind \cref{thm:lower-bound}. Like many prior works on lower bounds for pure privacy, our proof is based on a packing argument. Concretely, let $\cX$ be a family of datasets  such that all distinct $X,X'\in \cX$ are $\ell$-adjacent and let $\Theta$ be the output metric space. For each $X\in \cX,$ the goal is to privately release some $\theta_X$ from $\Theta$. If for all distinct $X,X'\in\cX$, it holds for some $\ell>0,$
\begin{itemize}
    \item[\textit{(i)}] $\dist_{\Theta}\paren{\theta_X,\theta_{X'}} \ge \alpha$,
    \item[\textit{(ii)}]  $\card{\cX}\gtrsim  \exp(\e\ell)\,,$
    \item[\textit{(iii)}] all distinct $X,X'\in \cX$ are $\ell$-adjacent.\footnote{$X,X'\in \cX$ are $\ell$-adjacent if there is a path of length $\ell$ between $X$,$X'$, such that all neighboring datasets in this path are adjacent.}
\end{itemize}
Then for every $\e$-DP mechanism $\cM : \cX \to \Theta$ there exists a dataset $X^*\in \cX$ such that $\dist_{\Theta}\paren{\theta_{X^*}, \cM(X^*)}\ge \Omega(\alpha)$ with probability $\Omega(1)$.
In our setting, $\Theta = \R^{d\times d}$ equipped with the Schatten $p$-distance, datasets $X = \set{x_1,\ldots, x_n}\subset\cB_2^d(1)$, and the corresponding covariances are $\theta_{X} = \tfrac{1}{n}\sum_{i=1}^n x_ix_i^\top$.

First, let us focus on the more challenging moderate- and large-sample regimes.  Our approach is to reduce the problem of separating covariance matrices (quadratic functions of datasets) to the problem of separating linear functions of datasets in a lower dimensional space.\footnote{This approach is similar in spirit to the technique from \cite{nikolov2023private} that was used for DP lower bounds for $k$-way marginals.}

Suppose, for some suitable $\Omega(d) < k < d$ and $m=d-k$  we are able to construct a family $\cA,$ of size $\exp\Paren{\Omega(km)},$ of $k\times m$ matrices that are pair-wise $m$-separated in nuclear norm and such that $\max_{A\in \cA}\max_{j\in [m]}\Normt{a_i}\leq 1$ (i.e.  all columns live in $\cB^k_2(1)$). 
Note that this implies for distinct $A,B\in \cA,$ $\normsp{A-B}\geq m^{1/p}.$ 

For each $A\in \cA$, we construct a dataset $X_A$ of points $x_1,\ldots, x_n \in \R^d$ as follows: for a fixed $b$ satisfying $b\cdot m \le n$, partition the indices $i\in  [n]$ into $m$ blocks of size $b$, and set all $x_i$ with $i$ in the $j$-th block (for $j\in[m]$)  to
$
    u_j := \frac{1}{\sqrt{2}}(a_j, e_j)\,, 
$
where $e_j \in \R^m$ is the $j$-th vector of the standard basis in $\R^m$ and we used the notation $(a_j,e_j)$ to denote the vector obtained concatenating $a_j$ and $e_j.$ Set the remaining $x_i$'s to the zero vector. Note that $x_1,\ldots,x_n \in \cB_2^d(1)$, and that all $X_A,X_B$ are $b m$-adjacent.

Now if we write the covariance $\Sigma(X_A)$ in block form with respect to
$\R^{k+m}=\R^k\oplus\R^m$,
\[
\Sigma(X_A)=\begin{pmatrix}(\Sigma(X_A))_{11} & (\Sigma(X_A))_{12}\\ (\Sigma(X_A))_{21} & (\Sigma(X_A))_{22}\end{pmatrix}\,,
\]
one can show that
$(\Sigma(X_A))_{12} = \frac{   b}{n}\sum_{s=1}^m \Paren{u_j(A)u_j(A)^\top}_{12} = 
\frac{   b}{n}\cdot\frac12\sum_{s=1}^m a_je_j^\top=\frac{   b}{2n}\,A\,.
$
Because distinct $A,B\in \cA$ are $m^{1/p}$-separated in Schatten $p$-norm, then $(\Sigma(X_A))_{12}$ and $(\Sigma(X_B))_{12}$ are also $\Paren{\frac{b}{2n}\cdot m^{1/p}}$-separated in Schatten $p$-norm. This immediately implies $\Omega\Paren{\frac{b\cdot m^{1/p}}{n}}$-separation of $\Sigma(X_A)$ and $\Sigma(X_B)$. In addition, note that for each $A\in \cA$, $\Tr(\Sigma(X_A)) \le \frac{bm}{n}:=\tau$ (since $\norm{u_j} \le 1$).


Now in the large-sample regime $n\gtrsim \frac{d^2}{\e \tau}$, we take $m\approx k \approx d/2$ and $b = \Theta(d/\e)$ (note that $mb\le n$ as required). We get the desired separation $\alpha \ge \Omega\Paren{\frac{d^{1+1/p}}{\e n}}$ and $\Omega(d^2)$-adjacency. Thus we only need to check that $\card{\cA}\ge \exp(\Omega(d^2))$ is larger than $\exp(\e bm) = \exp(\Theta(d^2))$. Here it is possible to carefully choose the constant in the definition of $b$ so that this inequality indeed holds.

In the moderate-sample regime $\frac{d}{\e  \tau} \lesssim n\lesssim \frac{d^2}{\e  \tau}$, we once again take the same $b = \Theta(d/\e).$ However, this time $m$ cannot be as large as $\Theta(d)$. Instead, we use the largest possible $m \approx n/b = \Theta\Paren{n\e/d}$. 
We get the desired separation 
\begin{align*}
\alpha \ge \Omega(1)\cdot {\Paren{\frac{bm}{n}}^{1/p}\cdot \Paren{\frac{b}{n}}^{1-1/p}} = \Omega(1)\cdot {\tau^{1/p}\cdot \Paren{\frac{d}{\e n}}^{1-1/p}} \,.
\end{align*}
As in the large-sample regime, we need to check that $\card{\cA}\ge \exp(\Omega(km))\ge \exp(\Omega(dm))$ is larger than $\exp(\e bm) = \exp(\Theta(dm))$. With a careful choice of the constants, we get the desired lower bound in this regime.

We have reduced our lower bound construction to the design of a large family $\cA$ of $k\times m$ matrices whose columns have (Euclidean) norm at most $1$ such that all distinct $A,B\in \cA$ are well separated in Schatten $p$-norm. First, it is helpful to restrict our requirements even further: instead of requiring column norms to be at most $1$, we require the \emph{spectral norm} to be at most $1$. We now only need to find a Schatten $p$-norm packing inside the unit spectral norm ball. For square matrices, optimal packings of this kind were studied in \cite{hinrichs2017entropy}. Direct application of these results to the rectangular case gives suboptimal bounds, so we provide our own and remarkably simple argument for the rectangular case. 

We generate $N = \exp(\Omega(km))$ Gaussian matrices $G_1,\ldots, G_N\simiid \cN(0,\sigma^2)^{m\times k}$, where $\sigma$ is chosen so that the average spectral norm of $G_i$ is $1/2$. First, observe that for distinct $G_i,G_j$, their difference is also a Gaussian matrix $G_i-G_j\sim N(0,2\sigma^2)^{k\times m}$, and using chi-squared concentration together with a union bound, one can show that all distinct $G_i,G_j$ are $\Omega(\sqrt{m})$-separated in Frobenius distance.\footnote{Formally the separation should be the square root of the smaller dimension, but the constraint $k>\Omega(d)$ implies that $k\ge \Omega(m)$, so $\min\set{k,m}\ge \Omega(m)$.}

However, the whole sample $G_1,\ldots,G_N$ is not a suitable choice for $\cA$ since even though the spectral norm of Gaussian matrices concentrates very well, the sample size is huge, and with high probability the sample contains many matrices with large spectral norm. But since the Frobenius separation property is preserved if we remove (arbitrary) samples, we can simply remove all $G_i$ with spectral norm larger than $1$. This immediately gives us the desired family of matrices with the desired separation in Frobenius norm. Furthermore, the spectral norm constraint is so strong that we get the desired (maximal possible) separation for all other Schatten norms. For example, by Cauchy-Schwarz inequality, $\normf{G_i-G_j}^2 \le \normn{G_i-G_j}\cdot \norm{G_i-G_j}$, and since $ \norm{G_i-G_j} \le \norm{G_i} + \norm{G_j} \le 2$, we get $\normn{G_i-G_j} \ge \Omega(m)$. Similar bounds 
$
    \normsp{G_i-G_j}\ge \Omega(m^{1/p})
$
can also be obtained for all Schatten $p$-norms. This is the maximal possible separation in this setting, since spectral norm $1$ implies that Schatten $p$-norms of $G_i$ cannot be larger than $m^{1/p}$.


To obtain \cref{thm:lower-bound}, there are still two parameter regimes we need to consider. First, the construction above does not work in the case $d=1,$ since it requires splitting the $d$ coordinates into two nontrivial blocks. We prove the lower bound for $d=1$ in the large-sample regime separately.\footnote{For $d=1$, large and moderate sample regimes coincide.} This one-dimensional lower bound can be shown directly via standard DP packing arguments.

Finally, it remains to prove a lower bound in the small-sample regime $n \lesssim \frac{d}{\e \tau}$. For this lower bound, each dataset $X_v$ consists of several copies of the same vector $v\in \cV$, where $\cV$ is a sufficiently dense $\Omega(1)$-packing inside $\cB_2^d(1)$, and copies of the zero vector. The corresponding covariances have rank $1$, hence their differences have rank at most $2$, so using this family of datasets we can derive the desired lower bound in all Schatten $p$-norms simultaneously (using the same DP packing argument we used in other regimes).

\paragraph{From second to higher moments}
The same lower-bound technique extends naturally to empirical moment tensors
\[
T_q(X)=\frac1n\sum_{i=1}^n x_i^{\otimes q}.
\]
For tensors, the analogues of the spectral, Frobenius, and nuclear norms are the injective norm $\norm{\cdot}$, Frobenius norm $\normf{\cdot}$, and projective norm $\normn{\cdot}$, respectively. The pure-DP packing argument is unchanged; the only modification is in the geometric embedding used to construct the hard datasets. Instead of embedding a matrix $A\in\R^{k\times m}$ into a cross-covariance block, we embed a tensor
$
A\in \R^k\otimes(\R^m)^{\otimes(q-1)}
$
into a $q$-way cross-moment block. Concretely, for $J=(j_2,\ldots,j_q)\in[m]^{q-1}$, we use points of the form
$
u_J(A)=\frac1{\sqrt q}\left(A_{\cdot,J},e_{j_2},\ldots,e_{j_q}\right),
$
so that the corresponding cross-block of $T_q(X_A)$ is proportional to $A$. Thus separating empirical moment tensors reduces to constructing a large packing of tensors bounded in injective norm and separated in the injective, Frobenius, and projective norms. A Gaussian packing argument gives such a family with separations of order
$\Omega(1),\; \Omega(m^{(q-1)/2}),\; \Omega(m^{q-1})$
respectively. Plugging this into the same packing argument yields the tensor lower bounds in \cref{thm:lower-bound-tensors}.
\section{Additional future work}\label{section:future-work}
Beyond the outstanding open questions introduced in \cref{sec:results-tensors} and formally stated in \cref{sec:conjecture}, a related and still poorly understood direction is higher-order moment release under computational
efficiency constraints. Even if the geometric conjecture from
\cref{sec:results-tensors} is true, and perturb-and-project mechanisms are
statistically optimal for tensors, such mechanism are unlikely to be
computationally tractable in general. It would therefore be interesting to
understand what utility guarantees are achievable by computationally efficient
mechanisms for this problem.
\begin{ack}
We thank Salil Vadhan for useful discussions.

\textbf{Funding.}
Walter McKelvie was supported in part by NSF GRFP
award 2140743 and PDaSP grant TIP-2453009.

\textbf{Competing interests.}
The authors declare no competing interests.
\end{ack}

\bibliography{bib/custom}

@article{songzhang2026kls,
  author  = {Song, Zhao and Zhang, Xinzhi},
  title   = {An {$O(1)$} Bound for the {KLS} Constant},
  journal = {arXiv preprint arXiv:2610.01447},
  year    = {2026},
  doi     = {10.48550/arXiv.2610.01447}
}

@article{bizeulklartaglehec2026kls,
  author  = {Bizeul, Pierre and Klartag, Boaz and Lehec, Joseph},
  title   = {Presenting a Proof of the {Kannan--Lov{\'a}sz--Simonovits} Conjecture},
  journal = {arXiv preprint arXiv:2610.05474},
  year    = {2026},
  doi     = {10.48550/arXiv.2610.05474}
}

@article{li1998relative,
  title={Relative perturbation theory: I. Eigenvalue and singular value variations},
  author={Li, Ren-Cang},
  journal={SIAM Journal on Matrix Analysis and Applications},
  volume={19},
  number={4},
  pages={956--982},
  year={1998},
  publisher={SIAM}
}

@article{hinrichs2017entropy,
  title={Entropy numbers of embeddings of Schatten classes},
  author={Hinrichs, Aicke and Prochno, Joscha and Vybiral, Jan},
  journal={Journal of Functional Analysis},
  volume={273},
  number={10},
  pages={3241--3261},
  year={2017},
  publisher={Elsevier}
}

@inproceedings{hardt2010geometry,
  title={On the geometry of differential privacy},
  author={Hardt, Moritz and Talwar, Kunal},
  booktitle={Proceedings of the forty-second ACM symposium on Theory of computing},
  pages={705--714},
  year={2010}
}

@inproceedings{cohen2024perturb,
  title={Perturb-and-project: differentially private similarities and marginals},
  author={Cohen-Addad, Vincent and d'Orsi, Tommaso and Epasto, Alessandro and Mirrokni, Vahab and Zhong, Peilin},
  booktitle={Proceedings of the 41st International Conference on Machine Learning},
  pages={9161--9179},
  year={2024}
}

@inproceedings{
d2026purely,
title={On Purely Private Covariance Estimation},
author={Tommaso d'Orsi and Gleb Novikov},
booktitle={37th International Conference on Algorithmic Learning Theory},
year={2026},
url={https://openreview.net/forum?id=5Bsj3Sqc38}
}

@inproceedings{nikolov2013geometry,
  title={The geometry of differential privacy: the sparse and approximate cases},
  author={Nikolov, Aleksandar and Talwar, Kunal and Zhang, Li},
  booktitle={Proceedings of the forty-fifth annual ACM symposium on Theory of computing},
  pages={351--360},
  year={2013}
}

@inproceedings{hardt2010multiplicative,
  title={A multiplicative weights mechanism for privacy-preserving data analysis},
  author={Hardt, Moritz and Rothblum, Guy N},
  booktitle={2010 IEEE 51st annual symposium on foundations of computer science},
  pages={61--70},
  year={2010},
  organization={IEEE}
}

@inproceedings{kasiviswanathan2010price,
  title={The price of privately releasing contingency tables and the spectra of random matrices with correlated rows},
  author={Kasiviswanathan, Shiva Prasad and Rudelson, Mark and Smith, Adam and Ullman, Jonathan},
  booktitle={Proceedings of the forty-second ACM symposium on Theory of computing},
  pages={775--784},
  year={2010}
}

@article{talwar2014private,
  title={Private empirical risk minimization beyond the worst case: The effect of the constraint set geometry},
  author={Talwar, Kunal and Thakurta, Abhradeep and Zhang, Li},
  journal={arXiv preprint arXiv:1411.5417},
  year={2014}
}

@article{dwork2015efficient,
	title={Efficient algorithms for privately releasing marginals via convex relaxations},
	author={Dwork, Cynthia and Nikolov, Aleksandar and Talwar, Kunal},
	journal={Discrete \& Computational Geometry},
	volume={53},
	pages={650--673},
	year={2015},
	publisher={Springer}
}

@inproceedings{dwork2006calibrating,
	title={Calibrating noise to sensitivity in private data analysis},
	author={Dwork, Cynthia and McSherry, Frank and Nissim, Kobbi and Smith, Adam},
	booktitle={Theory of Cryptography: Third Theory of Cryptography Conference, TCC 2006, New York, NY, USA, March 4-7, 2006. Proceedings 3},
	pages={265--284},
	year={2006},
	organization={Springer}
}

@inproceedings{nikolov2023private,
  title={Private query release via the johnson-lindenstrauss transform},
  author={Nikolov, Aleksandar},
  booktitle={Proceedings of the 2023 Annual ACM-SIAM Symposium on Discrete Algorithms (SODA)},
  pages={4982--5002},
  year={2023},
  organization={SIAM}
}

@article{dong2022differentially,
  title={Differentially Private Covariance Revisited},
  author={Dong, Wei and Liang, Yuting and Yi, Ke},
  journal={Advances in Neural Information Processing Systems},
  volume={35},
  pages={850--861},
  year={2022}
}

@ARTICLE{fingerprinting-codes-approx-dp,
  title     = "Fingerprinting codes and the price of approximate differential
               privacy",
  author    = "Bun, Mark and Ullman, Jonathan and Vadhan, Salil",
  journal   = "SIAM J. Comput.",
  publisher = "Society for Industrial \& Applied Mathematics (SIAM)",
  volume    =  47,
  number    =  5,
  pages     = "1888--1938",
  month     =  jan,
  year      =  2018,
  language  = "en"
}

@INCOLLECTION{de-lower-bounds-dp,
  title     = "Lower bounds in differential privacy",
  booktitle = "Theory of Cryptography",
  author    = "De, Anindya",
  publisher = "Springer Berlin Heidelberg",
  pages     = "321--338",
  series    = "Lecture Notes in Computer Science",
  year      =  2012,
  address   = "Berlin, Heidelberg"
}

@INPROCEEDINGS{blr-smalldb,
  title           = "A learning theory approach to non-interactive database
                     privacy",
  booktitle       = "Proceedings of the fortieth annual {ACM} symposium on
                     Theory of computing",
  author          = "Blum, Avrim and Ligett, Katrina and Roth, Aaron",
  publisher       = "ACM",
  month           =  may,
  year            =  2008,
  address         = "New York, NY, USA",
  conference      = "STOC '08: Symposium on Theory of Computing",
  location        = "Victoria British Columbia Canada"
}

@inbook{vadhan-complexity-of-dp,
  author = {Salil Vadhan},
  title = {The Complexity of Differential Privacy},
  year = {2017},
  journal = {Tutorials on the Foundations of Cryptography},
  pages = {347-450},
  publisher = {Springer, Yehuda Lindell, ed.},
  url = {https://link.springer.com/chapter/10.1007/978-3-319-57048-8_7},
  language = {eng},
}

@book{covering-number-of-ball,
  author = {Vershynin, Roman},
  title  = {High-Dimensional Probability: An Introduction with Applications in Data Science},
  note   = {Second edition draft, November 28, 2025. See Corollary 4.2.11 (covering numbers of the Euclidean ball)},
  year   = {2025}
}

@ARTICLE{laurent-massart-chi-squared,
  title     = "Adaptive estimation of a quadratic functional by model selection",
  author    = "Laurent, B and Massart, P",
  journal   = "Ann. Stat.",
  publisher = "Institute of Mathematical Statistics",
  volume    =  28,
  number    =  5,
  pages     = "1302--1338",
  month     =  oct,
  year      =  2000
}

@book{vershynin-hdp,
  author    = {Vershynin, Roman},
  title     = {High-Dimensional Probability: An Introduction with Applications in Data Science},
  publisher = {Cambridge University Press},
  year      = {2018},
  series    = {Cambridge Series in Statistical and Probabilistic Mathematics},
  volume    = {47},
  doi       = {10.1017/9781108231596},
  isbn      = {9781108231596}
}

@article{kls,
author = {Kannan, Ravindran and László, Lovász and Simonovits, Miklos},
year = {1995},
month = {12},
pages = {541-559},
title = {Isoperimetric problems for convex bodies and a localization lemma},
volume = {13},
journal = {Discrete Comput. Geom.},
doi = {10.1007/BF02574061}
}
\bibliographystyle{unsrtnat}

\appendix

\section{Algorithm for Private Matrix Release}\label{sec:upper-bound}
In this section we prove \cref{thm:upper-bound}. 
\paragraph{Running time.}
We briefly justify that \cref{algorithm:covariance-estimation-schatten-norm}
is polynomial time. The only nontrivial steps are sampling the nuclear-norm
Laplace perturbation and computing the Euclidean projection
\[
    \Pi_{r}(Y)
    \in
    \arg\min_{X\in \cB_*^{d\times d}(r)} \|Y-X\|_F .
\]

First, the perturbation step is an instantiation of the \(K\)-norm mechanism of
\cite{hardt2010geometry} for the norm \(\|\cdot\|_*\) on
\(\mathbb R^{d\times d}\). The nuclear-norm ball admits a polynomial-time weak
separation oracle: given
\(X=U\operatorname{diag}(\sigma(X))V^\top\), we compute
\[
    \|X\|_*=\sum_i \sigma_i(X).
\]
If \(\|X\|_*>1\), then any subgradient \(G\in\partial\|X\|_*\) satisfies
\[
    \|G\|\le 1
    \qquad\text{and}\qquad
    \langle G,X\rangle=\|X\|_*,
\]
and therefore separates \(X\) from \(B_*^{d\times d}(1)\). Hence the standard
separation-oracle implementation of the \(K\)-norm mechanism gives a
polynomial-time implementation of the perturbation step. Concretely,
the nuclear-norm ball is polynomially well-rounded in the
ambient Euclidean space $\mathbb{R}^{d\times d}$:
\[
    B_F(1/\sqrt d)
    \subseteq
    \cB_*^{d\times d}(1)
    \subseteq
    B_F(1),
\]
where $B_F(a):=\{X:\|X\|_F\le a\}$.
Together with the weak separation oracle, this allows us to apply
the sampling construction of
\cite[Section~8 and Appendix~A]{hardt2010geometry}.

We must account for the effect of approximate sampling on privacy.
For a privacy parameter $\eta>0$, let
\[
    q_\eta(Z)
    \propto
    \exp\left(-\frac{\eta n}{2}\|Z\|_*\right)
\]
be the ideal noise density. Since neighboring inputs differ by at
most $2/n$ in nuclear norm, the ideal release $\Sigma+Z$ is
$\eta$-differentially private.
The construction of \cite{hardt2010geometry}, with its sampling
and oracle accuracies chosen sufficiently small, provides an
expected-polynomial-time implementation whose noise density
$\widetilde q_\eta$ satisfies
\[
    e^{-\gamma}q_\eta(Z)
    \le
    \widetilde q_\eta(Z)
    \le
    e^\gamma q_\eta(Z)
\]
almost everywhere, for the accuracy parameter $\gamma>0$ chosen
below. This pointwise multiplicative guarantee is essential:
total-variation approximation alone would not suffice for pure DP.

For neighboring inputs $\Sigma,\Sigma'$ and almost every output $Y$,
\[
    \widetilde q_\eta(Y-\Sigma)
    \le
    e^\gamma q_\eta(Y-\Sigma)
    \le
    e^{\eta+\gamma}q_\eta(Y-\Sigma')
    \le
    e^{\eta+2\gamma}\widetilde q_\eta(Y-\Sigma').
\]
Thus the implemented matrix release is
$(\eta+2\gamma)$-differentially private.
We take
\[
    \eta=\frac{\varepsilon}{4},
    \qquad
    \gamma=\min\left\{\frac{\varepsilon}{8},1\right\}.
\]
The implemented matrix release is then
$\varepsilon/2$-differentially private. Composing it with the
unchanged $\varepsilon/2$-private scalar Laplace release, and
applying the projection as post-processing, gives pure
$\varepsilon$-differential privacy.

This implementation changes only absolute constants in the
utility bounds. Indeed, reducing the ideal matrix privacy
parameter from $\varepsilon/2$ to $\varepsilon/4$ doubles the
noise scale. Moreover, for every measurable noise event $A$,
\[
    \Pr(\widetilde Z\in A)
    \le e^\gamma\Pr(Z\in A),
\]
where $\widetilde Z$ and $Z$ have densities
$\widetilde q_\eta$ and $q_\eta$, respectively. Since $\gamma\le1$,
the exponentially small failure probabilities in the norm bounds
remain exponentially small. The scalar Laplace mechanism and
the projection-radius rule are unchanged.

It remains to justify the projection step. Let
\[
    Y=U\operatorname{diag}(s_1,\ldots,s_d)V^\top
\]
be a singular value decomposition, with \(s_i\ge 0\). By the standard reduction
of unitarily invariant projection problems to singular values, the Euclidean
projection of \(Y\) onto the nuclear-norm ball is obtained by projecting the
vector \(s=(s_1,\ldots,s_d)\) onto the \(\ell_1\)-ball of radius \(r\):
\[
    \min_{x_i\ge 0,\ \sum_i x_i\le r}
    \sum_{i=1}^d (s_i-x_i)^2.
\]
If \(\sum_i s_i\le r\), then the minimizer is \(x=s\). Otherwise, the minimizer
has the soft-thresholding form
\[
    x_i=(s_i-\lambda)_+,
\]
where \(\lambda\ge 0\) is chosen so that
\[
    \sum_{i=1}^d (s_i-\lambda)_+=r.
\]
The threshold \(\lambda\) can be found after sorting the singular values, or by
bisection, in polynomial time. Therefore the projection step requires only an
SVD and a polynomial-time thresholding computation. Consequently,
\cref{algorithm:covariance-estimation-schatten-norm} runs in polynomial time.

\begin{lemma}[Canonical Schatten projection onto the nuclear-norm ball]
\label{lem:canonical-schatten-projection-nuclear-ball}
Let \(Y\in\mathbb R^{d\times d}\), and let
\[
    Y=U\operatorname{diag}(s_1,\ldots,s_d)V^\top
\]
be an SVD of \(Y\), where \(s_i=\sigma_i(Y)\ge 0\). Let \(r\ge 0\). Define
\[
    P_r(Y)
    :=
    U\operatorname{diag}\bigl((s_i-\lambda)_+\bigr)V^\top,
\]
where \(\lambda\ge 0\) is chosen so that
\[
    \sum_{i=1}^d (s_i-\lambda)_+\le r,
\]
with equality whenever \(\|Y\|_*>r\).

Then, for every \(p\in[1,\infty]\),
\[
    P_r(Y)\in
    \arg\min_{\|X\|_*\le r}\normsp{Y-X}.
\]
In particular, the same soft-thresholded matrix is a Schatten-\(p\) projection
onto the nuclear-norm ball for every \(p\in[1,\infty]\) and coincides with the orthogonal projection.
\end{lemma}

\begin{proof}
If \(\|Y\|_*\le r\), then \(Y\) is feasible, so the minimum value is \(0\),
and the claim is immediate with \(\lambda=0\). Hence assume
\[
    \|Y\|_*=\sum_i s_i>r.
\]

We first reduce the matrix problem to a vector problem on singular values. For
any feasible matrix \(X\), write
\[
    x_i:=\sigma_i(X).
\]
Then \(x_i\ge 0\) and
\[
    \sum_i x_i=\|X\|_*\le r.
\]
By Mirsky's inequality for Schatten norms (see, for example, theorem 4.7 in \cite{li1998relative}), for every \(p\in[1,\infty]\),
\[
    \|(s_i-x_i)_{i=1}^d\|_{\ell_p}
    \le
    \normsp{Y-X}.
\]
Conversely, for any vector \(x\in\mathbb R_+^d\) with \(\sum_i x_i\le r\), the
matrix
\[
    X=U\operatorname{diag}(x_i)V^\top
\]
is feasible and satisfies
\[
    \normsp{Y-X}
    =
    \|(s_i-x_i)_{i=1}^d\|_{\ell_p}.
\]
Therefore the matrix projection problem is equivalent to the vector problem
\[
    \min_{x_i\ge 0,\ \sum_i x_i\le r}
    \|(s_i-x_i)_{i=1}^d\|_{\ell_p}.
\]

We now solve this vector problem.

First consider \(1<p<\infty\). Since \(x\mapsto x^{1/p}\) is increasing,
it is equivalent to minimize
\[
    \sum_i |s_i-x_i|^p.
\]
At an optimizer, one has \(0\le x_i\le s_i\) for every \(i\), because replacing
any \(x_i>s_i\) by \(s_i\) decreases the objective and preserves feasibility.
The constraint is active:
\[
    \sum_i x_i=r,
\]
since otherwise one could increase some coordinate with \(x_i<s_i\) and improve
the objective.

Thus the problem becomes
\[
    \min_{0\le x_i\le s_i,\ \sum_i x_i=r}
    \sum_i (s_i-x_i)^p.
\]
The KKT conditions imply that for every coordinate with \(x_i>0\),
\[
    p(s_i-x_i)^{p-1}=\mu
\]
for a common multiplier \(\mu\ge 0\). Hence
\[
    s_i-x_i=\lambda
\]
for all positive coordinates, where
\[
    \lambda:=\left(\frac{\mu}{p}\right)^{1/(p-1)}.
\]
For coordinates with \(x_i=0\), the KKT conditions imply \(s_i\le \lambda\).
Therefore
\[
    x_i=(s_i-\lambda)_+.
\]
The value of \(\lambda\) is chosen so that
\[
    \sum_i (s_i-\lambda)_+=r.
\]
This gives the claimed soft-thresholding formula. For \(1<p<\infty\), the
objective is strictly convex in the vector \(x\), so the singular-value vector
of the minimizer is unique; the Schatten-\(p\) projection is unique as well.

Now consider \(p=1\). The vector problem is
\[
    \min_{x_i\ge 0,\ \sum_i x_i\le r}
    \sum_i |s_i-x_i|.
\]
For every feasible \(x\),
\[
    \sum_i |s_i-x_i|
    \ge
    \left|\sum_i s_i-\sum_i x_i\right|
    \ge
    \sum_i s_i-r.
\]
The soft-thresholded vector
\[
    x_i=(s_i-\lambda)_+
\]
with
\[
    \sum_i x_i=r
\]
satisfies \(0\le x_i\le s_i\), and therefore
\[
    \sum_i |s_i-x_i|
    =
    \sum_i(s_i-x_i)
    =
    \sum_i s_i-r.
\]
Thus it attains the minimum. Hence the same soft-thresholded matrix
\(P_r(Y)\) is a Schatten-\(1\) projection. The minimizer need not be unique.

Finally consider \(p=\infty\). The vector problem is
\[
    \min_{x_i\ge 0,\ \sum_i x_i\le r}
    \max_i |s_i-x_i|.
\]
For \(\delta\ge 0\), there exists a feasible \(x\) with
\[
    \max_i |s_i-x_i|\le \delta
\]
only if
\[
    \sum_i (s_i-\delta)_+\le r.
\]
Indeed, the condition \(|s_i-x_i|\le \delta\) and \(x_i\ge 0\) forces
\[
    x_i\ge (s_i-\delta)_+,
\]
so feasibility implies
\[
    \sum_i (s_i-\delta)_+\le \sum_i x_i\le r.
\]
Therefore the optimal value is at least the smallest \(\delta\ge 0\) satisfying
\[
    \sum_i (s_i-\delta)_+\le r.
\]
Let \(\lambda\) be this smallest value. Since \(\sum_i s_i>r\), this \(\lambda\)
satisfies
\[
    \sum_i (s_i-\lambda)_+=r.
\]
Now choose
\[
    x_i=(s_i-\lambda)_+.
\]
Then \(x\) is feasible and
\[
    |s_i-x_i|
    =
    \begin{cases}
        \lambda, & s_i>\lambda,\\
        s_i, & s_i\le \lambda,
    \end{cases}
    \le \lambda.
\]
Thus
\[
    \max_i |s_i-x_i|\le \lambda.
\]
By the lower bound above, this is optimal. Hence the same soft-thresholded
matrix \(P_r(Y)\) is also a Schatten-\(\infty\) projection. Again, the minimizer
need not be unique.

Combining the cases \(1<p<\infty\), \(p=1\), and \(p=\infty\), the canonical
soft-thresholded matrix \(P_r(Y)\) is a Schatten-\(p\) projection onto the
nuclear-norm ball for every \(p\in[1,\infty]\).
\end{proof}


\begin{proof}[Proof of \cref{thm:upper-bound}]
Pure differential privacy of this mechanism follows from privacy of the $k$-norm mechanism $\Sigma \mapsto \Sigma+Z$, Laplace mechanism $\normn{\Sigma} \mapsto \normn{\Sigma} + \text{Lap}(4/\varepsilon n)$, and the composition lemma (\cref{lemma:differential-privacy-composition}) and the postprocessing lemma (\cref{lemma:differential-privacy-post-processing}) (see also more detailed explanation in \cite{d2026purely}; their projection mechanism for Frobenius norm estimation uses the same $\hat{\Sigma}$ and $\hat{t}$).

Now let us show accuracy. Let
\[
    \alpha:=\frac{d}{\varepsilon n},
    \qquad
    t:=\normn{\Sigma}.
\]
Recall that the mechanism outputs
\[
    \tilde\Sigma=P_r(\hat\Sigma),
    \qquad
    \hat\Sigma=\Sigma+Z,
\]
where \(P_r\) is the canonical soft-thresholding projection from
\cref{lem:canonical-schatten-projection-nuclear-ball}. Also recall that the
radius is chosen by
\[
    r :=
    \begin{cases}
        0, & \hat t\le 100\alpha,\\
        \hat t+100\alpha, & \hat t>100\alpha,
    \end{cases}
\]
where
\[
    \hat t=t+\eta.
\]

We work on the event
\[
    \mathcal E
    :=
    \left\{
        \normop{Z}\le C\alpha,
        \quad
        \normn{Z}\le C d\alpha,
        \quad
        |\eta|\le 10\alpha
    \right\}.
\]
By \cref{thm:nuclear-mechanism-norm-bound} and the Laplace tail bound,
\[
    \Pr(\mathcal E)\ge 1-2^{-\Omega(d)}.
\]
All estimates below are on \(\mathcal E\).

We split into three regimes.

\paragraph{Case 1: \(t\le \alpha\).}
Since \(|\eta|\le 10\alpha\), we have
\[
    \hat t=t+\eta\le 11\alpha<100\alpha.
\]
Hence \(r=0\), so \(\tilde\Sigma=0\). Therefore, for every
\(p\in[1,\infty]\),
\[
    \normsp{\tilde\Sigma-\Sigma}
    =
    \normsp{\Sigma}
    \le
    \normn{\Sigma}
    =
    t.
\]
This gives the third term in the desired minimum.

\paragraph{Case 2: \(\alpha<t<120\alpha\).}
We use only the trivial nuclear-norm bound. Since \(\normn{\tilde\Sigma}\le r\),
\[
    \normsp{\tilde\Sigma-\Sigma}
    \le
    \normn{\tilde\Sigma-\Sigma}
    \le
    \normn{\tilde\Sigma}+\normn{\Sigma}
    \le
    r+t.
\]
If \(r=0\), then \(r+t=t\le 120\alpha\). If \(r\neq 0\), then
\[
    r=\hat t+100\alpha=t+\eta+100\alpha
    \le 120\alpha+10\alpha+100\alpha
    =
    230\alpha.
\]
Thus in all cases
\[
    r=O(\alpha),
\]
and therefore
\[
    \normsp{\tilde\Sigma-\Sigma}
    \le O(\alpha).
\]

Now the desired right-hand side is \(\Omega(\alpha)\). Indeed, for
\(1<p<\infty\),
\[
    \frac{d^{1+1/p}}{\varepsilon n}
    =
    d^{1/p}\alpha
    \ge \alpha,
\]
and
\[
    \left(\frac d{\varepsilon n}\right)^{1-1/p}t^{1/p}
    =
    \alpha^{1-1/p}t^{1/p}
    \ge \alpha,
\]
because \(t>\alpha\). Also \(t>\alpha\). Hence
\[
    \min\left\{
        \frac{d^{1+1/p}}{\varepsilon n},
        \left(\frac d{\varepsilon n}\right)^{1-1/p}t^{1/p},
        t
    \right\}
    \ge \alpha.
\]
The endpoint cases are consistent with this: for \(p=1\), the desired minimum is
\[
    \min\{d\alpha,t\}\ge \alpha,
\]
and for \(p=\infty\), using the convention \(1/\infty=0\) and
\(t^{1/\infty}=1\), the desired minimum is
\[
    \min\{\alpha,\alpha,t\}=\alpha.
\]
Thus the theorem holds in the medium regime.

\paragraph{Case 3: \(t\ge 120\alpha\).}
Now the radius contains \(\Sigma\). Indeed, on \(\mathcal E\),
\[
    \hat t=t+\eta\ge t-10\alpha\ge 110\alpha>100\alpha.
\]
Therefore the mechanism enters the second branch, and
\[
    r=t+\eta+100\alpha.
\]
Hence
\[
    t+90\alpha\le r\le t+110\alpha.
\]
In particular,
\[
    r\ge t,
\]
so
\[
    \Sigma\in \mathcal B_*^{d\times d}(r),
\]
and also
\[
    r\le t+110\alpha\le 2t,
\]
because \(t\ge 120\alpha\).

Set
\[
    Y:=\hat\Sigma=\Sigma+Z,
    \qquad
    \Delta:=\tilde\Sigma-\Sigma.
\]

We first prove
\[
    \normop{\Delta}\le 2\normop{Z}.
\]
Let
\[
    Y=U\operatorname{diag}(s_i)V^\top
\]
be an SVD. Since \(\tilde\Sigma=P_r(Y)\), by
\cref{lem:canonical-schatten-projection-nuclear-ball},
\[
    \tilde\Sigma
    =
    U\operatorname{diag}\bigl((s_i-\lambda)_+\bigr)V^\top
\]
for some \(\lambda\ge 0\).

If \(\normn{Y}\le r\), then \(\lambda=0\), so \(\tilde\Sigma=Y\), and hence
\[
    \normop{\Delta}
    =
    \normop{Y-\Sigma}
    =
    \normop{Z}.
\]

Assume now that \(\normn{Y}>r\). Then
\[
    \sum_i (s_i-\lambda)_+=r.
\]
Let
\[
    a_i:=\sigma_i(\Sigma).
\]
By Weyl's inequality,
\[
    s_i\le a_i+\normop{Z}
\]
for every \(i\). Suppose for contradiction that
\[
    \lambda>\normop{Z}.
\]
Then
\[
    (s_i-\lambda)_+
    \le
    (a_i+\normop{Z}-\lambda)_+
    \le
    a_i
\]
for every \(i\). Therefore
\[
    \sum_i (s_i-\lambda)_+
    \le
    \sum_i a_i
    =
    \normn{\Sigma}
    =
    t
    <
    r,
\]
contradicting
\[
    \sum_i (s_i-\lambda)_+=r.
\]
Thus
\[
    \lambda\le\normop{Z}.
\]
Consequently,
\[
    \normop{Y-\tilde\Sigma}
    \le
    \lambda
    \le
    \normop{Z}.
\]
By the triangle inequality,
\[
    \normop{\Delta}
    =
    \normop{\tilde\Sigma-\Sigma}
    \le
    \normop{\tilde\Sigma-Y}
    +
    \normop{Y-\Sigma}
    \le
    2\normop{Z}.
\]
Hence, on \(\mathcal E\),
\[
    \normop{\Delta}\le O(\alpha).
\]

Next we prove the nuclear-norm bound. The canonical soft-thresholding map
\(P_r\) is one Schatten-\(1\) minimizer over the nuclear-norm ball. Since
\(\Sigma\) is feasible,
\[
    \normn{Y-\tilde\Sigma}
    \le
    \normn{Y-\Sigma}
    =
    \normn{Z}.
\]
Therefore
\[
    \normn{\Delta}
    \le
    \normn{\tilde\Sigma-Y}
    +
    \normn{Y-\Sigma}
    \le
    2\normn{Z}.
\]
Also,
\[
    \normn{\Delta}
    \le
    \normn{\tilde\Sigma}+\normn{\Sigma}
    \le
    r+t
    \le
    3t.
\]
Thus
\[
    \normn{\Delta}
    \le
    O(1)\min\{\normn{Z},t\}.
\]
Using \(\normn{Z}\le C d\alpha\) on \(\mathcal E\), we get
\[
    \normn{\Delta}
    \le
    O(1)\min\{d\alpha,t\}.
\]

Now let \(1<p<\infty\). Interpolating between operator norm and nuclear norm,
\[
    \normsp{\Delta}^p
    =
    \sum_i \sigma_i(\Delta)^p
    \le
    \normop{\Delta}^{p-1}\normn{\Delta}.
\]
Therefore
\[
    \normsp{\Delta}^p
    \le
    O(1)\alpha^{p-1}\min\{d\alpha,t\}.
\]
Taking \(p\)-th roots gives
\[
    \normsp{\Delta}
    \le
    O(1)
    \min\left\{
        d^{1/p}\alpha,
        \alpha^{1-1/p}t^{1/p}
    \right\}.
\]
Since \(\alpha=d/(\varepsilon n)\), this is
\[
    \normsp{\tilde\Sigma-\Sigma}
    \le
    O(1)
    \min\left\{
        \frac{d^{1+1/p}}{\varepsilon n},
        \left(\frac d{\varepsilon n}\right)^{1-1/p}
        \normn{\Sigma}^{1/p}
    \right\}.
\]
Moreover, since \(t\ge 120\alpha\),
\[
    \alpha^{1-1/p}t^{1/p}\le t.
\]
Thus adding the third term \(t=\normn{\Sigma}\) to the minimum does not change
the bound up to constants. This proves the claim for \(1<p<\infty\).

It remains to check \(p=1\) and \(p=\infty\).

For \(p=1\), the target bound is
\[
    O(1)\min\left\{
        \frac{d^2}{\varepsilon n},
        \normn{\Sigma}
    \right\}
    =
    O(1)\min\{d\alpha,t\}.
\]
In Case 1, the error is at most \(t\). In Case 2, the error is at most
\(O(\alpha)\), and \(\min\{d\alpha,t\}\ge \alpha\). In Case 3, the nuclear-norm
bound above gives
\[
    \normn{\tilde\Sigma-\Sigma}
    \le
    O(1)\min\{d\alpha,t\}.
\]
Thus the \(p=1\) case follows.

For \(p=\infty\), the target bound is, with the convention
\(1/\infty=0\) and \(t^{1/\infty}=1\),
\[
    O(1)\min\left\{
        \frac d{\varepsilon n},
        \frac d{\varepsilon n},
        \normn{\Sigma}
    \right\}
    =
    O(1)\min\{\alpha,t\}.
\]
In Case 1,
\[
    \normop{\tilde\Sigma-\Sigma}
    =
    \normop{\Sigma}
    \le
    \normn{\Sigma}
    =
    t.
\]
In Case 2,
\[
    \normop{\tilde\Sigma-\Sigma}
    \le
    \normn{\tilde\Sigma-\Sigma}
    \le
    O(\alpha).
\]
In Case 3, the operator-norm bound gives
\[
    \normop{\tilde\Sigma-\Sigma}
    \le
    O(\alpha).
\]
Therefore
\[
    \normop{\tilde\Sigma-\Sigma}
    \le
    O(1)\min\{\alpha,t\}.
\]
This proves the \(p=\infty\) case.

Combining the three regimes, with probability at least \(1-2^{-\Omega(d)}\),
for every \(p\in[1,\infty]\),
\[
    \normsp{\tilde\Sigma-\Sigma}
    \le
    O(1)\cdot
    \min\left\{
        \frac{d^{1+1/p}}{\varepsilon n},
        \left(\frac d{\varepsilon n}\right)^{1-1/p}
        \normn{\Sigma}^{1/p},
        \normn{\Sigma}
    \right\}.
\]
This completes the accuracy proof.
\end{proof}
\section{Lower Bound for Covariance Estimation}\label{sec:lower-bound}
In this section  we prove \cref{thm:lower-bound}. Note that if $\tau = 0$, the statement is obviously true. Henceforth, we assume that $\tau > 0$.

First we show that in the small sample regime ($n \le \frac{d}{\varepsilon \tau}$), the error cannot be smaller than $\Omega(\tau)$.

\begin{lemma}[Lower Bound in the Small Sample Regime]\label{lem:lower-bound-small}
    Let $n,d,p,\varepsilon, \tau, \cM$ be the same as in \cref{thm:lower-bound}, $K \ge 1$, and suppose that
    \[
    n \le \frac{Kd}{\varepsilon \tau}\,.
    \]

There exists a dataset  $X=(x_1,\dots,x_n)\subseteq \mathbb R^d$ with $\|x_i\|_2\le 1$
whose covariance
$\Sigma(X)\ :=\ \frac1n\sum_{i=1}^n x_i x_i^\top$
satisfies
$\Tr(\Sigma(X))\le\tau$,
such that with probability at least $0.9$,
\[
\normsp{\cM(X)-\Sigma(X)}
\ \ge\
e^{-K}\cdot c_1\cdot \tau\,,
\]
where $c_1>0$ is an absolute constant (independent of $n,d,p,\varepsilon, \tau, K, \cM, X$).
\end{lemma}

\begin{proof}
Set
\[
k \ :=\ \lceil \tau n\rceil
\qquad\text{and}\qquad
a \ :=\ \sqrt{\frac{\tau n}{k}}\ \in (0,1].
\]
Note that $k\le n$ since $\tau\le 1$, and that $k \le \tau n + 1$.

Consider the case $d=1$. Let $N=\lceil 10e^{\varepsilon k}\rceil$.
For each $j=0,\ldots,N-1$, set $t_j=j\tau/(N-1)$. Take $k$ copies
of $\sqrt{nt_j/k}$ and $n-k$ zeros. Each entry is at most $1$,
and the covariance is exactly $t_j\le\tau$.
Any two of these datasets differ in at most $k$ entries.
Their covariances differ by at least $\tau/(N-1)$, so
\cref{lem:packing-dp} gives error at least $\tau/(4(N-1))$
with probability at least $0.9$ on one of the datasets.
Since $\varepsilon k\le K+1$, this is at least $e^{-K}\tau/(40e)$. 

Consider the case $d\ge 2$.
Let $\Delta\in(0,1)$ be a fixed parameter chosen later, and let $\cV$ be a projective-space $\Delta$-packing of the unit sphere of size $\frac{1}{2}\cdot (2\Delta)^{1-d}$ as described in \cref{lem:packing-cov-matrices}.

For each $v\in \cV$, define a dataset $X_v=(x_1,\dots,x_n)\subseteq\R^d$ by
\[
x_1=\cdots=x_k := a v,
\qquad
x_{k+1}=\cdots=x_n := 0.
\]
Then $\|x_i\|_2\le 1$ for all $i$, and the covariance is
\[
\Sigma_v \ :=\ \Sigma(X_v)
\ =\ \frac{1}{n}\sum_{i=1}^n x_i x_i^\top
\ =\ \frac{k}{n}\,a^2\, v v^\top
\ =\ \tau\, v v^\top.
\]
In particular, $\Tr(\Sigma_v)=\tau$ for every $v\in \cV$.

We chose our packing such that for all distinct $u,v\in \cV$, the spectral norm of the rank-$2$ matrix $vv^\top - uu^\top$ is at least $\Delta$. Hence $\normsp{\Sigma_v-\Sigma_w}\ge \tau\cdot \Delta$ for all distinct $v,w\in V$ (and all $p\in[1,\infty]$).

Now let us pick $\Delta = e^{-K}/1000$. Then
\[
\ln(2\Delta) \ge \ln (200) + K \ge \ln(20) + K + \ln(10) \ge \frac{\ln 20}{d-1} + \frac{\e \tau n}{d-1} + \frac{\e}{d-1}\ge \frac{\ln 10 + \e k}{d-1}\,.
\]
Hence
\[
\card{\cV} \ge \frac{1}{2}\Paren{\frac{1}{2\Delta}}^{d-1} \ge 10 e^{\varepsilon k} \,,
\]
and we can use \cref{lem:packing-dp} with  $\Theta = \R^{d\times d}$, $\dist(\theta,\theta') = \normsp{\theta-\theta'}$, $\alpha = \tau\cdot \Delta/2$, $\beta = 0.9$, $N = \card{\cV}$, datasets $\Set{X_v}_{v\in \cV}$, and $\Set{\theta_i}_{i=1}^N = \Set{\Sigma_v}_{v\in \cV}$. Hence we get the desired bound with $c_1=1/800$.
\end{proof}

To show lower bounds in moderate and large sample regimes, we design datasets via block construction. It will allow us to use a large well-separated family of matrices to construct datasets with well-separated covariances.

\begin{lemma}[Block embedding via cross-covariance]\label{lem:block-embedding}
Let $k, m, d,    b, n \in \N$ be such that $d=k+m$ and $n \ge    b\cdot m$. Let $\cA\subseteq \R^{k\times m}$ be a family of matrices such that every $A\in\cA$ has all columns with Euclidean norm at most $1.$

For each $A\in\cA$ define vectors $u_j(A)\in\R^{k+m}$ by
\[
u_j(A)\ :=\ \frac{1}{\sqrt{2}}\,(A_{\cdot j},\,e_j),\qquad s\in[m],
\]
where $(e_j)_{j=1}^m$ is the standard basis of $\R^m$. Define the dataset
$X_A=(x_1,\dots,x_n)\subseteq \R^{k+m}$ to consist of $   b$ copies of each $u_j(A)$ for $j=1,\dots,m$, and $n-   b m$ copies of the zero vector.
Let
\[
\Sigma_A\ :=\ \Sigma(X_A)\ =\ \frac1n\sum_{i=1}^n x_i x_i^\top
\]
be the covariance of $X_A$. Then the following properties hold:
\begin{enumerate}
\item For all $A\in \cA$, all points in $X_A$ have Euclidean norm at most $1$.
\item For all $A,B\in\cA$, the datasets $X_A$ and $X_B$ differ in at most $   b m$ points.
\item For all $A,B\in\cA$ and all $p\in[1,\infty]$,
\[
\normsp{\Sigma(X_A)-\Sigma(X_B)}\ \ge\ \frac{   b}{2n}\normsp{A-B}\,.
\]
\end{enumerate}
\end{lemma}

\begin{proof}
Property 1 follows from the definition of $u_j(A)$:
\[
\|u_j(A)\|_2^2 \ =\ \frac12\big(\|A_{\cdot j}\|_2^2+\|e_j\|_2^2\big)
\ \le\ \frac12(1+1)\ =\ 1\,.
\]
The remaining points in $X_A$ are zeros, so $\|x_i\|_2\le 1$ for all $i\in[n]$.

Property 2 immediately follows from the definition of the datasets. 

It remains to show Property 3. Let us write $\Sigma_A$ in block form with respect to
$\R^{k+m}=\R^k\oplus\R^m$,
\[
\Sigma_A=\begin{pmatrix}(\Sigma_A)_{11} & (\Sigma_A)_{12}\\ (\Sigma_A)_{21} & (\Sigma_A)_{22}\end{pmatrix}\,.
\]
Let us show that
\[
(\Sigma_A)_{12} = (\Sigma_A)_{21}^\top\ =\ \frac{   b}{2n}\,A.
\]

Only nonzero points contribute to the covariance, so
\[
\Sigma_A \ =\ \frac1n\sum_{s=1}^m\sum_{t=1}^{   b} u_j(A)u_j(A)^\top
\ =\ \frac{   b}{n}\sum_{s=1}^m u_j(A)u_j(A)^\top.
\]
Writing $u_j(A)=\frac1{\sqrt2}\binom{A_{\cdot j}}{e_j}$ gives
\[
u_j(A)u_j(A)^\top
\ =\ \frac12
\begin{pmatrix}
A_{\cdot j}A_{\cdot j}^\top & A_{\cdot j}e_j^\top\\
e_jA_{\cdot j}^\top & e_je_j^\top
\end{pmatrix}.
\]
Summing over $j$ yields $\sum_{j=1}^m A_{\cdot j}e_j^\top = A$ and $\sum_{j=1}^m e_jA_{\cdot j}^\top=A^\top$,
hence
\[
(\Sigma_A)_{12}
\ =\ \frac{   b}{n}\cdot\frac12\sum_{s=1}^m A_{\cdot j}e_j^\top
\ =\ \frac{   b}{2n}\,A\,.
\]

Let $\Pi_k:\R^{k+m}\to\R^k$ and $\Pi_m:\R^{k+m}\to\R^m$ denote the coordinate projections, so that
\[
(\Sigma_A-\Sigma_B)_{12}\ =\ \Pi_k(\Sigma_A-\Sigma_B)\Pi_m^\top.
\]
Since $\norm{\Pi_k}=\norm{\Pi_m}=1$, we have
\[
\normsp{(\Sigma_A-\Sigma_B)_{12}}
\ =\ \normsp{\Pi_k(\Sigma_A-\Sigma_B)\Pi_m^\top}
\ \le\ \norm{\Pi_k}\cdot \normsp{\Sigma_A-\Sigma_B}\cdot \norm{\Pi_m}\le \normsp{\Sigma_A-\Sigma_B}\,,
\]
where we used $\normsp{MM'}\le \min\Set{\norm{M}\cdot\normsp{M'},\normsp{M'}\cdot\norm{M}}$ for all matrices $M, M'$ for which $MM'$ is defined.

Therefore,
\[
\normsp{\Sigma_A-\Sigma_B}
\ \ge\ \normsp{(\Sigma_A-\Sigma_B)_{12}}
\ =\ \frac{   b}{2n}\,\normsp{A-B}\,,
\]
as claimed.
\end{proof}

Now we need to construct the desired family of matrices $\cA$. The following lemma guarantees the existence of such a family:

\begin{lemma}[Packing in Schatten Norm Spaces]\label{lem:packing-schatten}
Let $k,m\in \N$.
There exists an absolute constant $C>0$ (independent of $m$ and $k$) and a set $\cA\subseteq\R^{k\times m}$ that satisfies the following properties:
\begin{enumerate}
\item (\emph{Large size}) $|\cA| \ge \exp\paren{k \cdot m \, / \, C}$.
\item (\emph{Bounded spectral norm}) $\|A\|\le 1$ for all $A\in\cA$.
\item (\emph{Schatten-$p$ separation}) For all distinct $A,B\in\cA$ and all $p\in[1,\infty]$,
\[
\normsp{A-B}\ \ge\  \min\set{k,m}^{1/p} \, /\, C.
\]
\end{enumerate}
\end{lemma}

\begin{proof}
Without loss of generality assume that $m\le k$. 
Let us fix a large enough absolute constant $C>0$. Its value will be chosen later. 
Observe that if $km \le C/2$, it is enough to show that there exists a set $\cA$ with just $2$ points. Obviously, the set that contains only zero and identity matrices satisfies the desired properties. Further we assume that $km > C/2$.

Let $N = 2\lceil \exp(k\cdot m \, / \, C)\rceil$, $\sigma=\frac{1}{4\sqrt{k}}$ and let $G_1,\ldots,G_N \simiid \cN(0,\sigma^2)^{k\times m}$.
First let us show that with probability at least $0.99$, for all distinct $i,j\in [N]$, $\normf{G_i-G_j}\ge \sqrt{m/10}$. Since $G_i-G_j \sim N(0,2\sigma^2)^{k\times m}$, the Laurent-Massart $\chi^2$ tail bound (\cref{lem:chi-squared-tail-bound}) implies that for all $t \ge 0$:
\[
\norm{G_i - G_j}^2 \ge  2\sigma^2 \cdot \Paren{km -  2\sqrt{km \cdot t}}
\]
with probability $1-\exp(-t)$. Let $t = \ln(100) + 2km/{C}$. Then for large enough $C$, $t \le km/100$ (since $km>C/2$ and $C$ is large enough). By union bound over all distinct $i,j\in [N]$, with probability at least $1-e^{-10}$,  
\[
\norm{G_i - G_j}^2 \ge m/8 - 2\sqrt{1/100}\cdot m/8 \ge m/8 - 0.2\cdot m/8 \ge m/10\,.
\]

Let $I\subseteq [N]$ be a set of indices such that $\norm{G_i} \le 1$. Let us show that with probability at least $0.99$, $\card{I} \ge N/2$. By \cref{lem:gaussian-matrix-spectral-norm}, for all $t\ge 0$,
\[
\|G_i\| \le \sigma \cdot \Paren{\sqrt k+\sqrt m+t}
\]
with probability $1-\exp(-t^2/2)$.
Since $m\le k$ and $\sigma=\frac{1}{4\sqrt{k}}$, we have
$\sigma(\sqrt k+\sqrt m)\le 1/2$.
Hence taking $t=2\sqrt{k}$, we get
\[
\Pr(\|G_i\|\le 1)\ \ge\ 1-e^{-2}\ \ge 0.8\,.
\]

By letting $Z_i \in \{0,1\} = \textbf{1}\brac{i \in I}$ so $\card{I} = \sum Z_i \ge 0.8N$, we use \cref{lem:bernstein} to find that 
\[
    \mathbb P\left[\card{I} < N/2\right] \le \exp\left(-\frac{9}{52}N\right)
\]
and so $\card{I} \ge N/2$ with probability at least $0.99$ when $N \ge 100$, 
which occurs if $km \ge C \ln(100)$. Note that if $km < C\ln(100)$, then the statement of the lemma is obvious: in this case $m\le C\ln(100)\le O(1)$, and we can take $N = 99$ points inside the unit ball separated by $1/99$ (all points can be aligned in one direction). Now, if we increase $C$, we do not violate the constraint $N = 99 \ge \exp(km/C)$, and hence we can make $m^{1/p}/C$ smaller than $1/99$ as required.

Hence with probability at least $0.9$, the set $\Set{G_i}_{i\in I}$ satisfies the first two properties. Let us fix such a set and call it $\cA$. Let us show that $\cA$ satisfies the third property. It is enough to show it for nuclear norm, since for all $M\in\R^{k\times m}$, $\normsp{M}\ge m^{1/p-1}\normn{M}$. By H\"older's inequality,
\[
\normf{A-B}^2 = \iprod{A-B, A-B} \le \normn{A-B}\cdot \norm{A-B}\,.
\]
Since $\normf{A-B}^2\ge m/10$, and $\norm{A-B}\le 2$, we get $\normn{A-B}\ge m/20$ as claimed.
\end{proof}

Now we are ready to prove the lower bounds. First we prove it for the moderate sample regime:

\begin{lemma}[Lower Bound in the Moderate Sample Regime]\label{lem:lower-bound-moderate}
    Let $n,d,p,\varepsilon, \tau, \cM$ be the same as in \cref{thm:lower-bound}, $K\ge 1$, and suppose that
    \[
\frac{Kd}{\varepsilon \tau} < n < \frac{d^2}{K\varepsilon \tau}\,.
    \]

There exists an absolute constant $c_2>0$ (independent of $n,d,p,\varepsilon, \tau, K, \cM, X$) such that if $K\ge 1/c_2$, then there exists a dataset  $X=(x_1,\dots,x_n)\subseteq \mathbb R^d$ with $\|x_i\|_2\le 1$
whose covariance
$\Sigma(X)\ :=\ \frac1n\sum_{i=1}^n x_i x_i^\top$
satisfies
$\Tr(\Sigma(X))\le \tau$,
such that with probability at least $0.9$,
\[
\normsp{\cM(X)-\Sigma(X)}
\ \ge\
c_2\cdot {\tau}^{1/p}\Paren{\frac{d}{\varepsilon n}}^{1-1/p}\,.
\]
\end{lemma}
\begin{proof}
Note that the constraint on $n$ implies $d>K^2$. In particular, since later we assume
$K\ge 1/c_2$, by choosing $c_2>0$ small enough we may assume $d\ge 2C'$.

Let $   b = \lfloor \frac{d}{C'\varepsilon} \rfloor$, where $C'\ge 1$ is a large enough absolute constant that we choose later. Since $d\ge 2C'$ and $\varepsilon\le 1$, we have
\[
1\le b \le \frac{d}{C'\varepsilon}
\qquad\text{and}\qquad
b\ge \frac{d}{2C'\varepsilon}.
\]
Moreover, since $n> \frac{Kd}{\varepsilon\tau}$, we have $\tau n > \frac{Kd}{\varepsilon}$. Hence, if $K C'\ge 2$, then
\[
b\le \frac{d}{C'\varepsilon} < \frac{\tau n}{KC'}\le \frac{\tau n}{2}.
\]

Let $m$ be the smallest natural number such that $m \cdot    b \ge \tau n/2$.  Note that $m\cdot b \le \tau n$. Indeed, if $m=1$, this follows from $b\le \tau n/2\le \tau n$. If $m>1$, then by minimality $(m-1)b<\tau n/2$, and hence
\[
mb < \frac{\tau n}{2}+b \le \tau n,
\]
where we used $b\le \tau n/2$.

We next show that $m$ is small compared to $d$. Since $mb\le \tau n$ and
$n<\frac{d^2}{K\varepsilon\tau}$, we have
\[
m\le \frac{\tau n}{b}
\le
\frac{d^2/(K\varepsilon)}{d/(2C'\varepsilon)}
=
\frac{2C'}{K}d.
\]
Thus, if $K\ge 6C'$, then $m\le d/3$. Hence, for $k:=d-m$, we have
\[
k=d-m\ge \frac{2d}{3}.
\]

Denote $k = d - m$. Consider the family $\cX$ of datasets from \cref{lem:block-embedding} with parameters $k,m,d,   b,n$, constructed from the family $\cA$ of matrices from \cref{lem:packing-schatten} with dimensions $k$ and $m$. 

The trace of each dataset is bounded by $   b m / n \le \tau$, and covariances of distinct datasets from $\cX$ are separated by 
\begin{align*}
\frac{   b}{n}\cdot \min\set{k,m}^{1/p}/C 
&\ge \frac{   b}{2n} \cdot \frac{m^{1/p}}{3^{1/p} C}
\\&\ge \frac{   b}{2Cn}\cdot \Paren{\frac{\tau n}{6   b}}^{1/p} 
\\&\ge \frac{\tau^{1/p}}{12C}\cdot \Paren{\frac{   b}{n}}^{1-1/p}
\\&\ge \frac{\tau^{1/p}}{24\cdot C\cdot C'}\cdot \Paren{\frac{d}{\e n}}^{1-1/p}\,,
\end{align*}
where the last inequality follows from $   b \ge \frac{1}{2}\frac{d}{C'\e}$ (and this inequality follows from $   b \ge 1$).

$\cX$ has size $\exp(km/C)$, where $C$ is the absolute constant from \cref{lem:packing-schatten}. If $C' \ge 10 C + 10$, we get
\[
C'd \ge 10Cd + 10d \ge 10C\cdot C'\cdot \e   b + 10d\,.
\]
Since $d \ge \sqrt{1/c_1}$, and we have $1/c_1 \ge (C')^4 > (C')^2C^2$, we get $d/C \ge 10\e   b + 10$.
Hence
\[
\Card{\cX} \ge \exp(km/C) \ge \exp(dm/(3C)) \ge 10\exp(\e    b m)\,,
\]
and we can use \cref{lem:packing-dp} with  $\Theta = \R^{d\times d}$, $\dist(\theta,\theta') = \normsp{\theta-\theta'}$, $\alpha = \frac{\tau^{1/p}}{12\cdot C\cdot C'}\cdot \Paren{\frac{d}{\e n}}^{1-1/p}$, $\beta = 0.9$, $N = \card{\cX}$, $\ell =    b m$, datasets $\cX$, and $\Set{\theta_i}_{i=1}^N = \Set{\Sigma(X)}_{X\in \cX}$. Hence we get the desired bound with $c_2=\min\set{\frac{1}{48\cdot C\cdot C'}, \frac{1}{(C')^4}}$, where $C' = 10 C + 100$, and $C$ is the absolute constant from \cref{lem:packing-schatten}.

\end{proof}

It remains to show the lower bound for the large sample regime.
Since the construction from \cref{lem:block-embedding} works only for $d>1$, we first deal with the case $d=1$.

\begin{lemma}[Lower Bound in the One-Dimensional Case]\label{lem:lower-bound-one-dim}
Let $n,d,p,\varepsilon,\tau,\cM$ be the same as in \cref{thm:lower-bound}, let $K\ge 1$, and suppose that $d=1$ and
\[
    n\ge \frac{1}{K\varepsilon\tau}.
\]
There exists a dataset $X=(x_1,\dots,x_n)\subseteq \mathbb R$ with $\abs{x_i}\le 1$
whose covariance
\[
\Sigma(X)\ :=\ \frac1n\sum_{i=1}^n x_i^2
\]
satisfies
\[
\Sigma(X)\le \tau,
\]
such that with probability at least $0.9$,
\[
\normsp{\cM(X)-\Sigma(X)}
\ \ge\
c_{3,K}\cdot \frac{1}{\varepsilon n},
\]
where $c_{3,K}>0$ depends only on $K$.
\end{lemma}

\begin{proof}
We split into two cases.

First suppose that
\[
    n\ge \frac{1}{\varepsilon\tau}.
\]
Let
\[
    r:=\left\lceil \frac{1}{\varepsilon}\right\rceil .
\]
Since $\tau\le 1$, the assumption $n\ge 1/(\varepsilon\tau)$ implies $n\ge r$.

Let
\[
    \alpha:=\frac{c_0}{\varepsilon n},
\]
where $c_0>0$ is a sufficiently small absolute constant chosen below, and let
\[
    N:=\left\lceil 10 e^{\varepsilon r}\right\rceil .
\]
For $s=1,\dots,N$, define
\[
    \sigma_s:=2(s-1)\alpha.
\]
We construct a dataset $X^{(s)}=(x_1^{(s)},\dots,x_n^{(s)})\subseteq \mathbb R$ by setting
\[
    x_1^{(s)}=\cdots=x_r^{(s)}
    :=
    \sqrt{\frac{n\sigma_s}{r}},
    \qquad
    x_{r+1}^{(s)}=\cdots=x_n^{(s)}:=0.
\]
Then
\[
    \Sigma(X^{(s)})
    =
    \frac1n\sum_{i=1}^n (x_i^{(s)})^2
    =
    \frac{r}{n}\cdot \frac{n\sigma_s}{r}
    =
    \sigma_s.
\]

We now check feasibility. Since
\[
    \varepsilon r\le 1+\varepsilon\le 2,
\]
we have
\[
    N-1 < 10 e^{\varepsilon r}\le 10e^2.
\]
Hence, for every $s\in[N]$,
\[
    \sigma_s
    \le
    2(N-1)\alpha
    \le
    \frac{20e^2 c_0}{\varepsilon n}.
\]
Since $n\ge 1/(\varepsilon\tau)$, we have $1/(\varepsilon n)\le \tau$, and therefore
\[
    \sigma_s\le 20e^2 c_0\,\tau.
\]
Choosing $c_0\le (20e^2)^{-1}$ gives
\[
    \Sigma(X^{(s)})=\sigma_s\le \tau.
\]

Moreover,
\[
    \abs{x_i^{(s)}}^2
    =
    \frac{n\sigma_s}{r}
    \le
    \frac{20e^2 c_0}{\varepsilon r}
    \le
    20e^2 c_0,
\]
because $\varepsilon r\ge 1$. Thus, after choosing again $c_0\le (20e^2)^{-1}$, all data points satisfy
\[
    \abs{x_i^{(s)}}\le 1.
\]

For distinct $s,t\in[N]$,
\[
    \abs{\Sigma(X^{(s)})-\Sigma(X^{(t)})}
    =
    \abs{\sigma_s-\sigma_t}
    \ge
    2\alpha.
\]
Also, any two datasets $X^{(s)},X^{(t)}$ differ in at most $r$ entries. Finally,
\[
    N\ge 10 e^{\varepsilon r}
    =
    \frac{e^{\varepsilon r}}{1-0.9}.
\]
Therefore, by \cref{lem:packing-dp} with
\[
    \Theta=\mathbb R,
    \qquad
    \dist(a,b)=\abs{a-b},
    \qquad
    \ell=r,
    \qquad
    \beta=0.9,
\]
there exists $s\in[N]$ such that, with probability at least $0.9$,
\[
    \normsp{\cM(X^{(s)})-\Sigma(X^{(s)})}
    =
    \abs{\cM(X^{(s)})-\Sigma(X^{(s)})}
    \ge
    \alpha
    =
    c_0\cdot \frac{1}{\varepsilon n}.
\]

Now suppose instead that
\[
    n<\frac{1}{\varepsilon\tau}.
\]
Since $d=1$, this means
\[
    n<\frac{d}{\varepsilon\tau}.
\]
Hence \cref{lem:lower-bound-small}, applied with its parameter equal to $1$, gives a dataset $X\subseteq\mathbb R$ with $\abs{x_i}\le 1$ and $\Sigma(X)=\tau$ such that, with probability at least $0.9$,
\[
    \normsp{\cM(X)-\Sigma(X)}
    \ge
    e^{-1}c_1\tau.
\]
On the other hand, our assumption
\[
    n\ge \frac{1}{K\varepsilon\tau}
\]
implies
\[
    \tau\ge \frac{1}{K\varepsilon n}.
\]
Therefore,
\[
    \normsp{\cM(X)-\Sigma(X)}
    \ge
    \frac{e^{-1}c_1}{K}\cdot \frac{1}{\varepsilon n}.
\]

Combining the two cases, the claim follows with
\[
    c_{3,K}:=
    \min\left\{
        c_0,\,
        \frac{e^{-1}c_1}{K}
    \right\}.
\]
\end{proof}

Now let us prove the lower bound for general $d$. The proof is very similar to the proof of \cref{lem:lower-bound-moderate}.

\begin{lemma}[Lower Bound in the Large Sample Regime]\label{lem:lower-bound-large}
    Let $n,d,p,\varepsilon, \tau, \cM$ be the same as in \cref{thm:lower-bound}, and suppose that for some $K\ge 1$
    \[
     n \ge \frac{d^2}{K\varepsilon \tau}\,.
    \]

There exists a dataset  $X=(x_1,\dots,x_n)\subseteq \mathbb R^d$ with $\|x_i\|_2\le 1$
whose covariance
$\Sigma(X)\ :=\ \frac1n\sum_{i=1}^n x_i x_i^\top$
satisfies
$\Tr(\Sigma(X))\le \tau$,
such that with probability at least $0.9$,
\[
\normsp{\cM(X)-\Sigma(X)}
\ \ge\
c_4\cdot \frac{d^{\,1+1/p}}{\varepsilon n}\,.
\]
where $c_4>0$ depends on $K$, and is an absolute constant (independent of $n,d,p,\varepsilon, \tau, \cM, X$). once $K$ is fixed.
\end{lemma}
\begin{proof}
Let $C'$ be the same absolute constant as in the proof of \cref{lem:lower-bound-moderate}. If $d < C' K$, we can restrict ourselves to one specific direction in $\R^d$ (e.g. $e_1$) and use \cref{lem:lower-bound-one-dim}. In this case we get the desired bound with $c_4 = c_{3,K} / (C'K)^2$, where $c_{3,K}$ is the  constant from \cref{lem:lower-bound-one-dim}.

Now consider the case $d \ge C'K$.  Since $d>1$, $m:=\lfloor d/2 \rfloor$ and $k := \lceil d/2 \rceil$ are both at least $1$. Let $   b = \lfloor \frac{d}{C'K\varepsilon} \rfloor$. Note that $   b \ge 1$, and hence $b \ge \frac{d}{2C'K\e}$.

Consider the family $\cX$ of datasets from \cref{lem:block-embedding} with parameters $k,m,d,   b,n$, constructed from the family $\cA$ of matrices from \cref{lem:packing-schatten} with dimensions $k$ and $m$. 
Covariances of the datasets from $\cX$ are separated by 
\[
\frac{   b}{2n}\cdot \min\set{k,m}^{1/p}/C 
\ge \frac{   b}{2n}\cdot d^{1/p}/(3C) 
\ge \frac{d^{1+1/p}}{12CC'K\e n}\,.
\]
The trace of each dataset is bounded by
\[
\frac{bm}{n}
\le
\frac{1}{n}\cdot \frac{d}{C'K\varepsilon}\cdot \frac d2
=
\frac{d^2}{2C'K\varepsilon n}
\le
\frac{\tau}{2C'}
\le \tau.
\]
The family $\cX$ has size $\exp(km/C)$. Since $C' \ge 10 C + 10$, we get
\[
C'd \ge 10Cd + 10d \ge 10C\cdot C'\cdot \e   b + 10d\,,
\]
and since $d\ge C'\ge C$, $d/C \ge 10\e   b + 10$.
Hence
\[
\Card{\cX} \ge \exp(km/C) \ge \exp(dm/(2C)) \ge 10\exp(\e    b m)\,,
\]
and we can use \cref{lem:packing-dp} with  $\Theta = \R^{d\times d}$, $\dist(\theta,\theta') = \normsp{\theta-\theta'}$, $\alpha = \frac{d^{1+1/p}}{24CC'K\e n}$, $\beta = 0.9$, $N = \card{\cX}$, $\ell =    b m$, datasets $\cX$, and $\Set{\theta_i}_{i=1}^N = \Set{\Sigma(X)}_{X\in \cX}$. Hence we get the desired bound with $c_4=
\min\set{
\frac{1}{24CC'K},
\frac{c_{3,K}}{(C'K)^2}
}$, where $C, C', c_{3,K}$ are the constants from \cref{lem:packing-schatten}, \cref{lem:lower-bound-moderate} and \cref{lem:lower-bound-one-dim}.
\end{proof}

Now we are ready to prove \cref{thm:lower-bound}.

\begin{proof}[Proof of \cref{thm:lower-bound}]
Let $K$ be sufficiently large and in particular $K \ge 1/c_2$, where $c_2$ is the absolute constant from \cref{lem:lower-bound-moderate}.
In each of the $3$ possible regimes ($n \le \frac{Kd}{\varepsilon \tau}$, $ \frac{Kd}{\varepsilon \tau} < n < \frac{\sqrt{K}d^2}{\e \tau}$, and $n \ge \frac{d^2}{\e n}$), there exists a dataset with error at least 
$\min\Set{e^{-K}c_1,c_2,c_4} \cdot \mu$, where
\[
\mu := \min\Set{
\frac{d^{\,1+1/p}}{\varepsilon n},
\  {\tau}^{1/p}\Paren{\frac{d}{\varepsilon n}}^{1-1/p}\,,
\  \tau}\,,
\]
and we get the desired lower bound with $c = \min\Set{e^{-K}c_1,c_2,c_4}$.
\end{proof}
\section{Higher Moments}\label{sec:lower-bound-higher-moments}
In this section we discuss higher moments release, and prove \cref{thm:main-lower-bound-tensors}. We state the related conjecture in \cref{sec:conjecture}. Along the way we introduce the definition and notation omitted from \cref{sec:results-tensors}.
Throughout this section, the tensor order $q\ge 2$ is fixed, and constants may depend on $q$.

\begin{definition}[Tensor space and empirical moment tensor]
Let $q \ge 2$. We denote by $\operatorname{Sym}^q(\mathbb R^d)$ the space of
order-$q$ symmetric tensors over $\mathbb R^d$. For a dataset
$X=(x_1,\ldots,x_n)\in(\mathbb R^d)^n$ with $\|x_i\|_2\le 1$ for all $i\in[n]$,
define its empirical order-$q$ moment tensor by
\[
T_q(X)
:=
\frac1n\sum_{i=1}^n x_i^{\otimes q}
\in \operatorname{Sym}^q(\mathbb R^d).
\]
\end{definition}

\begin{definition}[Injective and projective tensor norms]
For $T\in(\mathbb R^d)^{\otimes q}$, define its injective norm by
\[
\norm{T}
:=
\sup_{\|u_1\|_2,\ldots,\|u_q\|_2\le 1}
\left|
\left\langle T,u_1\otimes\cdots\otimes u_q\right\rangle
\right|.
\]
By Banach's theorem for symmetric tensors, if
$T\in\operatorname{Sym}^q(\mathbb R^d)$, then equivalently
\[
\norm{T}
=
\sup_{\|u\|_2\le 1}
\left|
\left\langle T,u^{\otimes q}\right\rangle
\right|.
\]

For $T\in(\mathbb R^d)^{\otimes q}$, define its projective norm by
\[
\normn{T}
:=
\inf\left\{
\sum_{j=1}^m |\lambda_j|:
T=\sum_{j=1}^m
\lambda_j u_{1,j}\otimes\cdots\otimes u_{q,j},
\ \|u_{\ell,j}\|_2\le 1
\right\}.
\]
Equivalently,
\[
\normn{T}
=
\inf\left\{
\sum_{j=1}^m
\|v_{1,j}\|_2\cdots\|v_{q,j}\|_2:
T=\sum_{j=1}^m
v_{1,j}\otimes\cdots\otimes v_{q,j}
\right\}.
\]
The projective and injective norms are dual to each other.
\end{definition}

\begin{definition}[Dataset adjacency and differential privacy]
Let
\[
\mathcal X_{n,d}
:=
\left\{
X=(x_1,\ldots,x_n)\in(\mathbb R^d)^n:
\|x_i\|_2\le 1 \text{ for all } i\in[n]
\right\}.
\]
Two datasets $X,X'\in\mathcal X_{n,d}$ are neighboring, denoted $X\sim X'$,
if they differ in at most one coordinate.
\end{definition}

\begin{definition}[Projective tensor adjacency]
For $\Delta>0$, two tensors
$T,T'\in\operatorname{Sym}^q(\mathbb R^d)$ are $\Delta$-neighbors in projective
norm, denoted
\[
T\sim_{\pi,\Delta}T',
\]
if
\[
\normn{T-T'}\le \Delta.
\]
\end{definition}

If $X\sim X'$ differ only by replacing $x$ with $y$, then
\[
T_q(X)-T_q(X')
=
\frac1n\left(x^{\otimes q}-y^{\otimes q}\right).
\]
Hence
\[
\normn{T_q(X)-T_q(X')}
\le
\frac1n\left(\normn{x^{\otimes q}}+\normn{y^{\otimes q}}\right)
=
\frac1n\left(\|x\|_2^q+\|y\|_2^q\right)
\le
\frac{2}{n}.
\]
Therefore
\[
X\sim X'
\quad\Longrightarrow\quad
T_q(X)\sim_{\pi,2/n}T_q(X').
\]

Thus, privacy with respect to $(2/n)$-projective tensor adjacency is a stronger
tensor-level notion: it protects all tensor pairs within projective distance
$2/n$, not only those arising from a one-sample change in the dataset.
Consequently, any mechanism private under $(2/n)$-projective tensor adjacency
remains private under the usual one-sample adjacency when applied to $T_q(X)$.

The lower bound below is proved for the weaker, dataset-level privacy notion.
Therefore it automatically applies also to mechanisms satisfying the stronger
$(2/n)$-projective tensor adjacency notion.

\begin{theorem}[Rewriting of \cref{thm:main-lower-bound-tensors}]\label{thm:lower-bound-tensors}
Fix an integer $q\ge 2$. Let $n,d\in \N$, $\varepsilon \in(0,1]$, and $\tau \in [0,1]$.
Let $\cM$ be an $\varepsilon$-differentially private mechanism that, on input a dataset
$X=(x_1,\dots,x_n)\subseteq \mathbb R^d$ with $\|x_i\|_2\le 1$, outputs an order-$q$ tensor
\[
    \cM(X)\in (\mathbb R^d)^{\otimes q}.
\]
For a dataset $X$, define its empirical order-$q$ moment tensor by
\[
    T_q(X)
    :=
    \frac1n\sum_{i=1}^n x_i^{\otimes q}.
\]

Then the following three lower bounds hold.

\begin{enumerate}
\item There exists a dataset $X=(x_1,\dots,x_n)\subseteq \mathbb R^d$ with $\|x_i\|_2\le 1$
whose moment tensor satisfies
\[
    \normn{T_q(X)}\le \tau,
\]
such that, with probability at least $0.9$,
\[
\normn{\cM(X)-T_q(X)}
\ge
c_q\cdot
\min\left\{
    \frac{d^q}{\varepsilon n},
    \tau
\right\}.
\]

\item There exists a dataset $X=(x_1,\dots,x_n)\subseteq \mathbb R^d$ with $\|x_i\|_2\le 1$
whose moment tensor satisfies
\[
    \normn{T_q(X)}\le \tau,
\]
such that, with probability at least $0.9$,
\[
\normf{\cM(X)-T_q(X)}
\ge
c_q\cdot
\min\left\{
    \frac{d^{(q+1)/2}}{\varepsilon n},
    \left(\frac{d}{\varepsilon n}\right)^{1/2}\cdot \tau^{1/2},
    \tau
\right\}.
\]

\item There exists a dataset $X=(x_1,\dots,x_n)\subseteq \mathbb R^d$ with $\|x_i\|_2\le 1$
whose moment tensor satisfies
\[
    \normn{T_q(X)}\le \tau,
\]
such that, with probability at least $0.9$,
\[
\norm{\cM(X)-T_q(X)}
\ge
c_q\cdot
\min\left\{
    \frac{d}{\varepsilon n},
    \tau
\right\}.
\]
\end{enumerate}

Here $c_q>0$ depends only on the tensor order $q$ and is independent of
$n,d,\varepsilon,\tau,\cM,X$. The datasets in the three items may be different.
\end{theorem}

The rest of the section focuses on proving \cref{thm:lower-bound-tensors}. Note that if $\tau = 0$, the statement is obviously true, hence we further assume that $\tau > 0$.

First we show that in the small sample regime ($n \le \frac{d}{\varepsilon \tau}$), the error cannot be smaller than $\Omega(\tau)$ in injective norm.

\begin{lemma}[Lower Bound in the Small Sample Regime]\label{lem:lower-bound-small-tensors}
    Let $n,d,q,\varepsilon, \tau, \cM$ be the same as in \cref{thm:lower-bound-tensors}, $K \ge 1$, and suppose that
    \[
    n \le \frac{Kd}{\varepsilon \tau}\,.
    \]

There exists a dataset  $X=(x_1,\dots,x_n)\subseteq \mathbb R^d$ with $\|x_i\|_2\le 1$
whose order-$q$ moment tensor
\[
T_q(X)\ :=\ \frac1n\sum_{i=1}^n x_i^{\otimes q}
\]
satisfies
\[
\normn{T_q(X)}\le\tau,
\]
such that with probability at least $0.9$,
\[
\norm{\cM(X)-T_q(X)}
\ \ge\
e^{-K}\cdot c_{1,q}\cdot \tau\,.
\]
Consequently, the same lower bound also holds for $\normf{\cdot}$ and $\normn{\cdot}$.
Here $c_{1,q}>0$ depends only on $q$ and is independent of $n,d,\varepsilon, \tau, K, \cM, X$.
\end{lemma}

\begin{proof}
Set
\[
k \ :=\ \lceil \tau n\rceil
\qquad\text{and}\qquad
a \ :=\ \Paren{\frac{\tau n}{k}}^{1/q}\ \in (0,1].
\]
Note that $k\le n$ since $\tau\le 1$, and that $k \le \tau n + 1$.

The case $d=1$ is the same as in the proof of \cref{lem:lower-bound-small}. Further we assume $d\ge 2$.

Let $\Delta\in(0,1)$ be a fixed parameter chosen later, and let $\cV$ be a projective-space $\Delta$-packing of the unit sphere of size $\frac{1}{2}\cdot (2\Delta)^{1-d}$ as described in \cref{lem:packing-cov-matrices}.

For each $v\in \cV$, define a dataset $X_v=(x_1,\dots,x_n)\subseteq\R^d$ by
\[
x_1=\cdots=x_k := a v,
\qquad
x_{k+1}=\cdots=x_n := 0.
\]
Then $\|x_i\|_2\le 1$ for all $i$, and the order-$q$ moment tensor is
\[
T_v \ :=\ T_q(X_v)
\ =\ \frac{1}{n}\sum_{i=1}^n x_i^{\otimes q}
\ =\ \frac{k}{n}\,a^q\, v^{\otimes q}
\ =\ \tau\, v^{\otimes q}.
\]
In particular, $\normn{T_v}=\tau$ for every $v\in \cV$.

We chose our packing such that for all distinct $u,v\in \cV$,
\[
\norm{v v^\top-u u^\top} \ge  \Delta
\]
Hence, by \cref{thm:injective-spectral-inequality},
\[
\norm{T_v-T_w}\ge \tau\Delta
\]
for all distinct $v,w\in \cV$. Since
\[
\norm{\cdot}\le \normf{\cdot}\le \normn{\cdot},
\]
the same separation lower bound also holds in Frobenius and projective norms.

Now let us pick $\Delta = e^{-K}/1000$. Then
\[
\ln\Paren{\frac{1}{2\Delta}} \ge \ln (500) + K \ge \ln(20) + K + \ln(10) \ge \frac{\ln 20}{d-1} + \frac{\e \tau n}{d-1} + \frac{\e}{d-1}\ge \frac{\ln 10 + \e k}{d-1}\,.
\]
Hence
\[
\card{\cV} \ge \frac{1}{2}\Paren{\frac{1}{2\Delta}}^{d-1} \ge 10 e^{\varepsilon k} \,,
\]
and we can use \cref{lem:packing-dp} with  $\Theta = (\R^d)^{\otimes q}$, $\dist(\theta,\theta') = \norm{\theta-\theta'}$, $\alpha = \tau\cdot \Delta/2$, $\beta = 0.9$, $N = \card{\cV}$, $\ell=k$, datasets $\Set{X_v}_{v\in \cV}$, and $\Set{\theta_i}_{i=1}^N = \Set{T_v}_{v\in \cV}$. Hence we get the desired bound with $c_{1,q}=c_q/2000$.
\end{proof}

To show lower bounds in moderate and large sample regimes, we design datasets via block construction. It will allow us to use a large well-separated family of tensors to construct datasets with well-separated empirical tensors.

\begin{lemma}[Block embedding via cross-moment]\label{lem:block-embedding-tensors}
Let $q\ge 2$ be fixed. Let $k,m,d,b,n\in\N$ be such that
\[
d=k+(q-1)m
\qquad\text{and}\qquad
n\ge b\cdot m^{q-1}.
\]
Let
\[
\cA\subseteq \R^k\otimes(\R^m)^{\otimes(q-1)}
\]
be a family of order-$q$ tensors such that, for every $A\in\cA$ and every
$J=(j_2,\dots,j_q)\in[m]^{q-1}$, the fiber
\[
A_{\cdot,J}:=A_{\cdot,j_2,\dots,j_q}\in\R^k
\]
satisfies
\[
\|A_{\cdot,J}\|_2\le 1.
\]

For each $A\in\cA$ and $J=(j_2,\dots,j_q)\in[m]^{q-1}$, define
\[
u_J(A)
:=
\frac{1}{\sqrt q}
\big(A_{\cdot,J},e_{j_2},\dots,e_{j_q}\big)
\in
\R^k\oplus(\R^m)^{\oplus(q-1)}=\R^d,
\]
where $(e_j)_{j=1}^m$ is the standard basis of $\R^m$.
Define the dataset $X_A=(x_1,\dots,x_n)\subseteq\R^d$ to consist of
$b$ copies of each $u_J(A)$ for $J\in[m]^{q-1}$, and
$n-bm^{q-1}$ copies of the zero vector. Let
\[
T_A
:=
T_q(X_A)
=
\frac1n\sum_{i=1}^n x_i^{\otimes q}
\]
be the order-$q$ moment tensor of $X_A$. Then the following properties hold:
\begin{enumerate}
\item For all $A\in\cA$, all points in $X_A$ have Euclidean norm at most $1$.
\item For all $A,B\in\cA$, the datasets $X_A$ and $X_B$ differ in at most
$b m^{q-1}$ points.
\item For all $A,B\in\cA$,
\[
\norm{T_A-T_B}
\ge
\frac{b}{q^{q/2}n}\norm{A-B},
\]
\[
\normf{T_A-T_B}
\ge
\frac{b}{q^{q/2}n}\normf{A-B},
\]
and
\[
\normn{T_A-T_B}
\ge
\frac{b}{q^{q/2}n}\normn{A-B}.
\]
\end{enumerate}
\end{lemma}

\begin{proof}
Property 1 follows from the definition of $u_J(A)$. Indeed, for
$J=(j_2,\dots,j_q)$,
\[
\|u_J(A)\|_2^2
=
\frac1q\left(
\|A_{\cdot,J}\|_2^2+\sum_{\ell=2}^q\|e_{j_\ell}\|_2^2
\right)
\le
\frac1q(1+q-1)
=
1.
\]
The remaining points in $X_A$ are zeros, so $\|x_i\|_2\le 1$ for all $i\in[n]$.

Property 2 immediately follows from the definition of the datasets.

It remains to show Property 3. Write
\[
\R^d=\R^k\oplus\R^m\oplus\cdots\oplus\R^m,
\]
with $q-1$ copies of $\R^m$. Let
\[
\Pi_1:\R^d\to\R^k,
\qquad
\Pi_\ell:\R^d\to\R^m,\quad \ell=2,\dots,q,
\]
be the corresponding coordinate projections. Consider the cross-block
\[
(\Pi_1\otimes\Pi_2\otimes\cdots\otimes\Pi_q)T_A
\in
\R^k\otimes(\R^m)^{\otimes(q-1)}.
\]
Only nonzero points contribute to $T_A$, so
\[
T_A
=
\frac1n\sum_{J\in[m]^{q-1}}\sum_{t=1}^b u_J(A)^{\otimes q}
=
\frac{b}{n}\sum_{J\in[m]^{q-1}}u_J(A)^{\otimes q}.
\]
For $J=(j_2,\dots,j_q)$, by definition of $u_J(A)$,
\[
(\Pi_1\otimes\Pi_2\otimes\cdots\otimes\Pi_q)u_J(A)^{\otimes q}
=
q^{-q/2}\,
A_{\cdot,J}\otimes e_{j_2}\otimes\cdots\otimes e_{j_q}.
\]
Therefore,
\[
(\Pi_1\otimes\Pi_2\otimes\cdots\otimes\Pi_q)T_A
=
\frac{b}{q^{q/2}n}
\sum_{J\in[m]^{q-1}}
A_{\cdot,J}\otimes e_{j_2}\otimes\cdots\otimes e_{j_q}
=
\frac{b}{q^{q/2}n}A.
\]
Hence
\[
(\Pi_1\otimes\Pi_2\otimes\cdots\otimes\Pi_q)(T_A-T_B)
=
\frac{b}{q^{q/2}n}(A-B).
\]

Since the coordinate projections have operator norm $1$, the map
\[
\Pi_1\otimes\Pi_2\otimes\cdots\otimes\Pi_q
\]
is a contraction for the injective norm, the Frobenius norm, and the projective norm. Therefore,
\[
\norm{T_A-T_B}
\ge
\norm{(\Pi_1\otimes\cdots\otimes\Pi_q)(T_A-T_B)}
=
\frac{b}{q^{q/2}n}\norm{A-B},
\]
\[
\normf{T_A-T_B}
\ge
\normf{(\Pi_1\otimes\cdots\otimes\Pi_q)(T_A-T_B)}
=
\frac{b}{q^{q/2}n}\normf{A-B},
\]
and
\[
\normn{T_A-T_B}
\ge
\normn{(\Pi_1\otimes\cdots\otimes\Pi_q)(T_A-T_B)}
=
\frac{b}{q^{q/2}n}\normn{A-B}.
\]
This proves Property 3.
\end{proof}

Now we need to construct the desired family of tensors $\cA$. The following lemma guarantees the existence of such family:

\begin{lemma}[Packing in Tensor Norm Spaces]\label{lem:packing-tensors}
Fix an integer $q\ge 2$. Let $k,m\in\N$ with $m\le k$, and set
\[
M:=m^{q-1}.
\]
There exists a constant $C_q>0$ depending only on $q$ and a set
\[
\cA\subseteq \R^k\otimes(\R^m)^{\otimes(q-1)}
\]
that satisfies the following properties:
\begin{enumerate}
\item (\emph{Large size}) $|\cA|\ge \exp(kM/C_q)$.
\item (\emph{Bounded injective norm}) $\norm{A}\le 1$ for all $A\in\cA$.
\item (\emph{Bounded fibers}) For every $A\in\cA$ and every
$J=(j_2,\dots,j_q)\in[m]^{q-1}$,
\[
\|A_{\cdot,J}\|_2\le 1.
\]
\item (\emph{Tensor norm separation}) For all distinct $A,B\in\cA$,
\[
\norm{A-B}\ge \frac1{C_q},
\qquad
\normf{A-B}\ge \frac{\sqrt M}{C_q},
\qquad
\normn{A-B}\ge \frac{M}{C_q}.
\]
\end{enumerate}
\end{lemma}

\begin{proof}
Let us fix a large enough constant $C_q>0$ depending only on $q$. Its value will be chosen later.

Observe first that if $kM\le C_q/2$, it is enough to take two points. Indeed, take
\[
\cA=\{0,e_1^{\otimes q}\}.
\]
All three norms of $e_1^{\otimes q}$ are equal to $1$, and after increasing $C_q$ if necessary, this gives the desired separation since $M\le kM\le C_q/2$. Further we assume that $kM>C_q/2$.

Let
\[
N=2\lceil \exp(kM/C_q)\rceil,
\qquad
\sigma=\frac{c_q}{\sqrt k},
\]
where $c_q>0$ is a sufficiently small constant depending only on $q$. Let
\[
G_1,\ldots,G_N\simiid \cN(0,\sigma^2)^{k\times m\times\cdots\times m}.
\]

First let us show that, with probability at least $0.99$, for all distinct
$i,j\in[N]$,
\[
\normf{G_i-G_j}\ge c_q\sqrt M.
\]
Indeed, $G_i-G_j$ has iid entries distributed as $\cN(0,2\sigma^2)$, and therefore
\[
\frac{\normf{G_i-G_j}^2}{2\sigma^2}\sim \chi^2_{kM}.
\]
By the Laurent--Massart $\chi^2$ lower-tail bound \cref{lem:chi-squared-tail-bound}, for all $t\ge 0$,
\[
\normf{G_i-G_j}^2
\ge
2\sigma^2\Paren{kM-2\sqrt{kM\cdot t}}
\]
with probability at least $1-\exp(-t)$. Taking
\[
t=\ln(100)+2kM/C_q
\]
and choosing $C_q$ sufficiently large, we have $t\le kM/100$. A union bound over all pairs $i\neq j$ then implies that, with probability at least $0.99$,
\[
\normf{G_i-G_j}^2\ge c_q M
\]
for all distinct $i,j\in[N]$.

Next, let us show that, with probability at least $0.99$, for all distinct
$i,j\in[N]$,
\[
\norm{G_i-G_j}\ge c_q.
\]
For a tensor $D\in \R^k\otimes(\R^m)^{\otimes(q-1)}$, its injective norm satisfies
\[
\norm{D}\ge \max_{J\in[m]^{q-1}}\|D_{\cdot,J}\|_2.
\]
For $D=G_i-G_j$, the fibers $D_{\cdot,J}$ are independent Gaussian vectors in
$\R^k$ with distribution $\cN(0,2\sigma^2 I_k)$. By a standard Gaussian lower-tail bound, for a sufficiently small constant $c_q>0$ depending only on $q$,
\[
\Pr\left(\|D_{\cdot,J}\|_2<c_q\right)\le \exp(-c k)
\]
for an absolute constant $c>0$. Hence
\[
\Pr\left(\norm{D}<c_q\right)
\le
\Pr\left(\max_J\|D_{\cdot,J}\|_2<c_q\right)
\le
\exp(-c kM).
\]
After increasing $C_q$ if necessary, a union bound over all pairs $i\neq j$ gives
\[
\norm{G_i-G_j}\ge c_q
\]
for all distinct $i,j\in[N]$ with probability at least $0.99$.

Now let
\[
I:=\{i\in[N]:\norm{G_i}\le 1\}.
\]
Then applying a Markov inequality to the expectation bound in \cref{lem:gaussian-tensor-injective-norm} and requiring $c_q \le \frac{1}{100 C_q}$, for the $C_q$ in the lemma, we have
\[
\Pr(\norm{G_i}\le 1)\ge 0.8.
\]
Let $Z_i=\mathbf 1\{i\in I\}$. Then $\E Z_i\ge 0.8$, and by \cref{lem:bernstein},
\[
\Pr\left(|I|<N/2\right)\le \exp(-cN).
\]
Thus, with probability at least $0.99$, we have $|I|\ge N/2$.

Combining the three high-probability events, there exists a realization such that
$|I|\ge N/2$, all tensors $\{G_i\}_{i\in I}$ have injective norm at most $1$, and all distinct pairs are separated in injective and Frobenius norm as above. Fix such a realization and define
\[
\cA:=\{G_i:i\in I\}.
\]
Then
\[
|\cA|\ge N/2\ge \exp(kM/C_q),
\]
and $\norm{A}\le 1$ for all $A\in\cA$.

The bounded-fiber property follows immediately from the injective norm bound. Indeed, for any $J\in[m]^{q-1}$,
\[
\|A_{\cdot,J}\|_2
=
\sup_{\|x\|_2=1}\left|\iprod{A,x\otimes e_{j_2}\otimes\cdots\otimes e_{j_q}}\right|
\le
\norm{A}
\le 1.
\]

It remains to prove projective-norm separation. For distinct $A,B\in\cA$, write
$D:=A-B$. By construction,
\[
\normf{D}^2\ge c_q M,
\qquad
\norm{D}\le \norm{A}+\norm{B}\le 2.
\]
By duality between the projective and injective tensor norms,
\[
\normf{D}^2
=
\iprod{D,D}
\le
\normn{D}\cdot \norm{D}.
\]
Therefore,
\[
\normn{A-B}=\normn{D}
\ge
\frac{\normf{D}^2}{\norm{D}}
\ge
c_q M.
\]
After decreasing $c_q$ and increasing $C_q$ if necessary, this gives all three claimed separations with constant $1/C_q$.
\end{proof}
Now we are ready to prove the lower bounds. First we prove it for the moderate sample regime:

\begin{lemma}[Lower Bound in the Moderate Sample Regime]\label{lem:lower-bound-moderate-tensors}
Let $q\ge 2$ be fixed. Let $n,d,\varepsilon,\tau,\cM$ be the same as in
\cref{thm:lower-bound-tensors}, $K\ge 1$, and suppose that
\[
    \frac{Kd}{\varepsilon \tau} < n < \frac{d^q}{K\varepsilon \tau}\,.
\]
There exists a constant $c_{2,q}>0$ depending only on $q$ such that, if
$K\ge 1/c_{2,q}$, then the following hold.

There exists a dataset $X=(x_1,\dots,x_n)\subseteq\mathbb R^d$ with
$\|x_i\|_2\le 1$ and $\normn{T_q(X)}\le\tau$ such that, with probability at least
$0.9$,
\[
\normn{\cM(X)-T_q(X)}
\ge
c_{2,q}\tau.
\]

There exists a dataset $X=(x_1,\dots,x_n)\subseteq\mathbb R^d$ with
$\|x_i\|_2\le 1$ and $\normn{T_q(X)}\le\tau$ such that, with probability at least
$0.9$,
\[
\normf{\cM(X)-T_q(X)}
\ge
c_{2,q}\Paren{\frac{\tau d}{\varepsilon n}}^{1/2}.
\]

There exists a dataset $X=(x_1,\dots,x_n)\subseteq\mathbb R^d$ with
$\|x_i\|_2\le 1$ and $\normn{T_q(X)}\le\tau$ such that, with probability at least
$0.9$,
\[
\norm{\cM(X)-T_q(X)}
\ge
c_{2,q}\frac{d}{\varepsilon n}.
\]
\end{lemma}

\begin{proof}
Let $C_q$ be the constant from \cref{lem:packing-tensors}. Let $C'_q\ge 1$ be a sufficiently large constant depending only on $q$, to be chosen later.

The constraint on $n$ implies
\[
    d^{q-1}>K^2.
\]
Since later we assume $K\ge 1/c_{2,q}$, by choosing $c_{2,q}>0$ small enough we may assume $d\ge 2C'_q$.

Let
\[
    b=\left\lfloor \frac{d}{C'_q\varepsilon}\right\rfloor .
\]
Since $d\ge 2C'_q$ and $\varepsilon\le 1$, we have
\[
1\le b\le \frac{d}{C'_q\varepsilon}
\qquad\text{and}\qquad
b\ge \frac{d}{2C'_q\varepsilon}.
\]
Moreover, since $n>Kd/(\varepsilon\tau)$, we have $\tau n>Kd/\varepsilon$. Hence, if $KC'_q\ge 2^q$, then
\[
b\le \frac{d}{C'_q\varepsilon}
<
\frac{\tau n}{KC'_q}
\le
\frac{\tau n}{2^q}.
\]

Let $m$ be the smallest natural number such that
\[
    b m^{q-1}\ge \frac{\tau n}{2^q}.
\]
Set
\[
    M:=m^{q-1}.
\]
Then
\[
    bM\le \tau n.
\]
Indeed, if $m=1$, this follows from $b\le \tau n/2^q\le \tau n$. If $m>1$, then by minimality
\[
    b(m-1)^{q-1}<\frac{\tau n}{2^q}.
\]
Since $m\le 2(m-1)$, we get
\[
    bm^{q-1}
    \le
    2^{q-1}b(m-1)^{q-1}
    <
    \frac{\tau n}{2}
    \le
    \tau n.
\]

We next show that $m$ is small compared to $d$. Since $bM\le \tau n$ and
$n<d^q/(K\varepsilon\tau)$, we have
\[
M\le \frac{\tau n}{b}
\le
\frac{d^q/(K\varepsilon)}{d/(2C'_q\varepsilon)}
=
\frac{2C'_q}{K}d^{q-1}.
\]
Therefore,
\[
m\le \Paren{\frac{2C'_q}{K}}^{1/(q-1)}d.
\]
Thus, if $K$ is large enough depending only on $q$ and $C'_q$, then
\[
(q-1)m\le \frac d3.
\]
Let
\[
    k:=d-(q-1)m.
\]
Then
\[
    k\ge \frac{2d}{3},
\]
and in particular $m\le k$.

Consider the family $\cX$ of datasets from \cref{lem:block-embedding-tensors} with
parameters $q,k,m,d,b,n$, constructed from the family $\cA$ from
\cref{lem:packing-tensors} with dimensions $k$ and $m$.

For every $A\in\cA$, by the triangle inequality for the projective norm,
\[
\normn{T_q(X_A)}
\le
\frac1n\sum_{i=1}^n \normn{x_i^{\otimes q}}
=
\frac1n\sum_{i=1}^n \|x_i\|_2^q
\le
\frac{bM}{n}
\le
\tau.
\]

For distinct datasets from $\cX$, \cref{lem:block-embedding-tensors} and
\cref{lem:packing-tensors} give the following separations:
\[
\normn{T_q(X_A)-T_q(X_B)}
\ge
\frac{b}{q^{q/2}n}\cdot \frac{M}{C_q}
\ge
\frac{\tau}{2^q q^{q/2}C_q},
\]
\begin{align*}
\normf{T_q(X_A)-T_q(X_B)}
&\ge
\frac{b}{q^{q/2}n}\cdot \frac{\sqrt M}{C_q}
\\&=
\frac{1}{q^{q/2}C_q}
\Paren{\frac{bM}{n}}^{1/2}
\Paren{\frac{b}{n}}^{1/2}
\\&\ge
\frac{1}{q^{q/2}C_q}
\Paren{\frac{\tau}{2^q}}^{1/2}
\Paren{\frac{d}{2C'_q\varepsilon n}}^{1/2},
\end{align*}
and
\[
\norm{T_q(X_A)-T_q(X_B)}
\ge
\frac{b}{q^{q/2}n}\cdot \frac{1}{C_q}
\ge
\frac{d}{2C'_q q^{q/2}C_q\varepsilon n}.
\]

The family $\cX$ has size at least $\exp(kM/C_q)$. Since $k\ge 2d/3$ and
$b\le d/(C'_q\varepsilon)$, by choosing $C'_q$ sufficiently large depending only
on $C_q$ and then choosing $c_{2,q}$ sufficiently small, we may ensure
\[
\frac{k}{C_q}\ge 10\varepsilon b+10.
\]
Hence
\[
\Card{\cX}
\ge
\exp(kM/C_q)
\ge
10\exp(\varepsilon bM).
\]

Now apply \cref{lem:packing-dp} three times, once with each of the metrics
\[
\dist_\pi(S,T)=\normn{S-T},
\qquad
\dist_F(S,T)=\normf{S-T},
\qquad
\dist(S,T)=\norm{S-T},
\]
with
\[
\Theta=(\R^d)^{\otimes q},
\qquad
\ell=bM,
\qquad
\beta=0.9,
\qquad
N=\Card{\cX}.
\]
The corresponding pairwise separations above give the three claimed lower
bounds, after decreasing $c_{2,q}>0$ if necessary.
\end{proof}

It remains to show the lower bound for the large sample regime.
Since the construction from \cref{lem:block-embedding-tensors} works only for $d>1$, we first deal with the case $d=1$.

\begin{lemma}[Lower Bound in the One-Dimensional Case]\label{lem:lower-bound-one-dim-tensors}
Let $n,d,q,\varepsilon,\tau,\cM$ be the same as in \cref{thm:lower-bound-tensors}, let $K\ge 1$, and suppose that $d=1$ and
\[
    n\ge \frac{1}{K\varepsilon\tau}.
\]
There exists a dataset $X=(x_1,\dots,x_n)\subseteq \mathbb R$ with $\abs{x_i}\le 1$
whose order-$q$ moment tensor
\[
T_q(X)\ :=\ \frac1n\sum_{i=1}^n x_i^{\otimes q}
\]
satisfies
\[
\normn{T_q(X)}\le \tau,
\]
such that with probability at least $0.9$,
\[
\norm{\cM(X)-T_q(X)}
\ \ge\
c_{3,q,K}\cdot \frac{1}{\varepsilon n}.
\]
Consequently, the same lower bound also holds for $\normf{\cdot}$ and $\normn{\cdot}$.
Here $c_{3,q,K}>0$ depends only on $q$ and $K$.
\end{lemma}

\begin{proof}
We split into two cases.

First suppose that
\[
    n\ge \frac{1}{\varepsilon\tau}.
\]
Let
\[
    r:=\left\lceil \frac{1}{\varepsilon}\right\rceil .
\]
Since $\tau\le 1$ and $n$ is an integer, the assumption $n\ge 1/(\varepsilon\tau)$ implies $n\ge r$.

Let
\[
    \alpha:=\frac{c_{0,q}}{\varepsilon n},
\]
where $c_{0,q}>0$ is a sufficiently small constant depending only on $q$, chosen below, and let
\[
    N:=\left\lceil 10 e^{\varepsilon r}\right\rceil .
\]
For $s=1,\dots,N$, define
\[
    \sigma_s:=2(s-1)\alpha.
\]
We construct a dataset $X^{(s)}=(x_1^{(s)},\dots,x_n^{(s)})\subseteq \mathbb R$ by setting
\[
    x_1^{(s)}=\cdots=x_r^{(s)}
    :=
    \Paren{\frac{n\sigma_s}{r}}^{1/q},
    \qquad
    x_{r+1}^{(s)}=\cdots=x_n^{(s)}:=0.
\]
Then
\[
    T_q(X^{(s)})
    =
    \frac1n\sum_{i=1}^n (x_i^{(s)})^{\otimes q}
    =
    \frac{r}{n}\cdot \frac{n\sigma_s}{r}
    =
    \sigma_s.
\]

We now check feasibility. Since
\[
    \varepsilon r\le 1+\varepsilon\le 2,
\]
we have
\[
    N-1 < 10 e^{\varepsilon r}\le 10e^2.
\]
Hence, for every $s\in[N]$,
\[
    \sigma_s
    \le
    2(N-1)\alpha
    \le
    \frac{20e^2 c_{0,q}}{\varepsilon n}.
\]
Since $n\ge 1/(\varepsilon\tau)$, we have $1/(\varepsilon n)\le \tau$, and therefore
\[
    \sigma_s\le 20e^2 c_{0,q}\,\tau.
\]
Choosing $c_{0,q}\le (20e^2)^{-1}$ gives
\[
    \normn{T_q(X^{(s)})}=\abs{\sigma_s}\le \tau.
\]

Moreover,
\[
    \abs{x_i^{(s)}}^q
    =
    \frac{n\sigma_s}{r}
    \le
    \frac{20e^2 c_{0,q}}{\varepsilon r}
    \le
    20e^2 c_{0,q},
\]
because $\varepsilon r\ge 1$. Thus, after choosing again $c_{0,q}\le (20e^2)^{-1}$, all data points satisfy
\[
    \abs{x_i^{(s)}}\le 1.
\]

For distinct $s,t\in[N]$,
\[
    \norm{T_q(X^{(s)})-T_q(X^{(t)})}
    =
    \abs{\sigma_s-\sigma_t}
    \ge
    2\alpha.
\]
Also, any two datasets $X^{(s)},X^{(t)}$ differ in at most $r$ entries. Finally,
\[
    N\ge 10 e^{\varepsilon r}
    =
    \frac{e^{\varepsilon r}}{1-0.9}.
\]
Therefore, by \cref{lem:packing-dp} with
\[
    \Theta=(\mathbb R)^{\otimes q},
    \qquad
    \dist(S,T)=\norm{S-T},
    \qquad
    \ell=r,
    \qquad
    \beta=0.9,
\]
there exists $s\in[N]$ such that, with probability at least $0.9$,
\[
    \norm{\cM(X^{(s)})-T_q(X^{(s)})}
    \ge
    \alpha
    =
    c_{0,q}\cdot \frac{1}{\varepsilon n}.
\]

Now suppose instead that
\[
    n<\frac{1}{\varepsilon\tau}.
\]
Since $d=1$, this means
\[
    n<\frac{d}{\varepsilon\tau}.
\]
Hence \cref{lem:lower-bound-small-tensors}, applied with its parameter equal to $1$, gives a dataset $X\subseteq\mathbb R$ with $\abs{x_i}\le 1$ and $\normn{T_q(X)}=\tau$ such that, with probability at least $0.9$,
\[
    \norm{\cM(X)-T_q(X)}
    \ge
    e^{-1}c_{1,q}\tau.
\]
On the other hand, our assumption
\[
    n\ge \frac{1}{K\varepsilon\tau}
\]
implies
\[
    \tau\ge \frac{1}{K\varepsilon n}.
\]
Therefore,
\[
    \norm{\cM(X)-T_q(X)}
    \ge
    \frac{e^{-1}c_{1,q}}{K}\cdot \frac{1}{\varepsilon n}.
\]

Combining the two cases, the claim follows with
\[
    c_{3,q,K}:=
    \min\left\{
        c_{0,q},\,
        \frac{e^{-1}c_{1,q}}{K}
    \right\}.
\]
Since $\norm{\cdot}\le \normf{\cdot}\le \normn{\cdot}$, the same lower bound also holds for $\normf{\cdot}$ and $\normn{\cdot}$.
\end{proof}
Now let us prove the lower bound for general $d$. The proof is very similar to the proof of \cref{lem:lower-bound-moderate-tensors}.

\begin{lemma}[Lower Bound in the Large Sample Regime]\label{lem:lower-bound-large-tensors}
Let $q\ge 2$ be fixed. Let $n,d,\varepsilon,\tau,\cM$ be the same as in
\cref{thm:lower-bound-tensors}, let $K\ge 1$, and suppose that
\[
     n \ge \frac{d^q}{K\varepsilon \tau}\,.
\]
There exists a constant $c_{4,q,K}>0$ depending only on $q$ and $K$ such that the following hold.

There exists a dataset $X=(x_1,\dots,x_n)\subseteq\mathbb R^d$ with
$\|x_i\|_2\le 1$ and $\normn{T_q(X)}\le\tau$ such that, with probability at least
$0.9$,
\[
\normn{\cM(X)-T_q(X)}
\ge
c_{4,q,K}\cdot \frac{d^q}{\varepsilon n}.
\]

There exists a dataset $X=(x_1,\dots,x_n)\subseteq\mathbb R^d$ with
$\|x_i\|_2\le 1$ and $\normn{T_q(X)}\le\tau$ such that, with probability at least
$0.9$,
\[
\normf{\cM(X)-T_q(X)}
\ge
c_{4,q,K}\cdot \frac{d^{(q+1)/2}}{\varepsilon n}.
\]

There exists a dataset $X=(x_1,\dots,x_n)\subseteq\mathbb R^d$ with
$\|x_i\|_2\le 1$ and $\normn{T_q(X)}\le\tau$ such that, with probability at least
$0.9$,
\[
\norm{\cM(X)-T_q(X)}
\ge
c_{4,q,K}\cdot \frac{d}{\varepsilon n}.
\]
\end{lemma}

\begin{proof}
Let $C'_q$ be the same constant as in the proof of
\cref{lem:lower-bound-moderate-tensors}, and let $C_q$ be the constant from
\cref{lem:packing-tensors}.

If $d<C'_qK$, we restrict ourselves to one specific direction in $\R^d$, say
$e_1$. Define the induced one-dimensional mechanism
\[
\cM_1(z_1,\ldots,z_n)
:=
\left\langle
\cM(z_1e_1,\ldots,z_ne_1), e_1^{\otimes q}
\right\rangle .
\]
This mechanism is $\varepsilon$-differentially private by post-processing.
Moreover, since $d\ge 1$ and
\[
n\ge \frac{d^q}{K\varepsilon\tau},
\]
we have
\[
n\ge \frac{1}{K\varepsilon\tau}.
\]
Thus \cref{lem:lower-bound-one-dim-tensors} applied to $\cM_1$ gives a one-dimensional
dataset $Z=(z_1,\ldots,z_n)\subseteq\R$ with $|z_i|\le 1$ and
$\normn{T_q(Z)}\le\tau$ such that, with probability at least $0.9$,
\[
\left|\cM_1(Z)-T_q(Z)\right|
\ge
c_{3,q,K}\frac{1}{\varepsilon n}.
\]
Now define $X=(z_1e_1,\ldots,z_ne_1)\subseteq\R^d$. Then $\|x_i\|_2\le 1$ and
$\normn{T_q(X)}\le\tau$. Also,
\[
\norm{\cM(X)-T_q(X)}
\ge
\left|
\left\langle
\cM(X)-T_q(X),e_1^{\otimes q}
\right\rangle
\right|
\ge
c_{3,q,K}\frac{1}{\varepsilon n}.
\]
Since $\norm{\cdot}\le\normf{\cdot}\le\normn{\cdot}$, the same lower bound also
holds for $\normf{\cdot}$ and $\normn{\cdot}$. Finally, since $d<C'_qK$, this
implies the three claimed bounds after decreasing $c_{4,q,K}$.

Now consider the case $d\ge C'_qK$. Choose $C'_q$ large enough so that
$d\ge 2(q-1)$ in this case. Set
\[
m:=\left\lfloor \frac{d}{2(q-1)}\right\rfloor,
\qquad
k:=d-(q-1)m,
\qquad
M:=m^{q-1}.
\]
Then $m,k\ge 1$, $d=k+(q-1)m$, and
\[
k\ge \frac d2,
\qquad
M\ge c_q d^{q-1}
\]
for some constant $c_q>0$ depending only on $q$.

Let
\[
   b=\left\lfloor \frac{d}{C'_qK\varepsilon}\right\rfloor .
\]
Since $d\ge C'_qK$ and $\varepsilon\le 1$, after increasing $C'_q$ if necessary we have
\[
b\ge 1
\qquad\text{and}\qquad
b\ge \frac{d}{2C'_qK\varepsilon}.
\]

Consider the family $\cX$ of datasets from \cref{lem:block-embedding-tensors} with
parameters $q,k,m,d,b,n$, constructed from the family $\cA$ from
\cref{lem:packing-tensors} with dimensions $k$ and $m$.

For every $A\in\cA$,
\[
\normn{T_q(X_A)}
\le
\frac1n\sum_{i=1}^n \normn{x_i^{\otimes q}}
=
\frac1n\sum_{i=1}^n \|x_i\|_2^q
\le
\frac{bM}{n}
\le
\frac{1}{n}\cdot \frac{d}{C'_qK\varepsilon}\cdot
\left(\frac{d}{2(q-1)}\right)^{q-1}
\le
\tau,
\]
where the last inequality follows from
$n\ge d^q/(K\varepsilon\tau)$ and by choosing $C'_q$ large enough depending only
on $q$.

For distinct datasets from $\cX$, \cref{lem:block-embedding-tensors} and
\cref{lem:packing-tensors} give
\[
\normn{T_q(X_A)-T_q(X_B)}
\ge
\frac{b}{q^{q/2}n}\cdot\frac{M}{C_q}
\ge
c_{q,K}\frac{d^q}{\varepsilon n},
\]
\[
\normf{T_q(X_A)-T_q(X_B)}
\ge
\frac{b}{q^{q/2}n}\cdot\frac{\sqrt M}{C_q}
\ge
c_{q,K}\frac{d^{(q+1)/2}}{\varepsilon n},
\]
and
\[
\norm{T_q(X_A)-T_q(X_B)}
\ge
\frac{b}{q^{q/2}n}\cdot\frac{1}{C_q}
\ge
c_{q,K}\frac{d}{\varepsilon n}.
\]

The family $\cX$ has size at least $\exp(kM/C_q)$. Since $k\ge d/2$ and
$b\le d/(C'_qK\varepsilon)$, by choosing $C'_q$ sufficiently large depending only
on $q$ and $C_q$, we have
\[
\frac{k}{C_q}\ge 10\varepsilon b+10.
\]
Hence
\[
\Card{\cX}
\ge
\exp(kM/C_q)
\ge
10\exp(\varepsilon bM).
\]

Now apply \cref{lem:packing-dp} three times, once with each metric
\[
\dist_\pi(S,T)=\normn{S-T},
\qquad
\dist_F(S,T)=\normf{S-T},
\qquad
\dist(S,T)=\norm{S-T},
\]
with
\[
\Theta=(\R^d)^{\otimes q},
\qquad
\ell=bM,
\qquad
\beta=0.9,
\qquad
N=\Card{\cX}.
\]
The three separation bounds above give the three claimed lower bounds, after
decreasing $c_{4,q,K}>0$ if necessary.
\end{proof}

Now we are ready to prove \cref{thm:lower-bound-tensors}.

\begin{proof}[Proof of \cref{thm:lower-bound-tensors}]
Let $K=K_q$ be a sufficiently large constant so that
\cref{lem:lower-bound-moderate-tensors} applies. We prove the three claimed bounds
separately, since the hard dataset may depend on the norm.

For the projective norm, use \cref{lem:lower-bound-small-tensors} if
\[
n\le \frac{Kd}{\varepsilon\tau},
\]
use \cref{lem:lower-bound-moderate-tensors} if
\[
\frac{Kd}{\varepsilon\tau}<n<\frac{d^q}{K\varepsilon\tau},
\]
and use \cref{lem:lower-bound-large-tensors} if
\[
n\ge \frac{d^q}{K\varepsilon\tau}.
\]
These lemmas give lower bounds, respectively, of order
\[
\tau,\qquad \tau,\qquad \frac{d^q}{\varepsilon n}.
\]
For the dataset produced by the corresponding lemma, this is always at least a
constant multiple of
\[
\min\left\{
\frac{d^q}{\varepsilon n},
\normn{T_q(X)}
\right\},
\]
because in the first two regimes $\normn{T_q(X)}\le\tau$, and in the first
regime in fact $\normn{T_q(X)}=\tau$.

For the Frobenius norm, use the same three regimes and the same three lemmas.
They give lower bounds, respectively, of order
\[
\tau,\qquad
\left(\frac{\tau d}{\varepsilon n}\right)^{1/2},
\qquad
\frac{d^{(q+1)/2}}{\varepsilon n}.
\]
For the produced dataset $X$, these dominate
\[
\min\left\{
\frac{d^{(q+1)/2}}{\varepsilon n},
\left(\frac{d}{\varepsilon n}\right)^{1/2}\normn{T_q(X)}^{1/2},
\normn{T_q(X)}
\right\},
\]
using $\normn{T_q(X)}\le\tau$.

For the injective norm, the same regime split gives lower bounds of order
\[
\tau,\qquad
\frac d{\varepsilon n},
\qquad
\frac d{\varepsilon n},
\]
which dominate
\[
\min\left\{
\frac d{\varepsilon n},
\normn{T_q(X)}
\right\}
\]
for the corresponding produced dataset $X$.

Taking the minimum of the constants from the three lemmas and three norm cases
gives a constant $c_q>0$ depending only on $q$. This completes the proof.
\end{proof}

\subsection{The Geometric Conjecture Behind the Tensor Upper Bound}
\label{sec:conjecture}

In this section we isolate the geometric statement that would imply matching
 upper bounds for higher-order tensor release. The natural
candidate is a projective-Laplace perturb-and-project strategy: add noise
adapted to the projective tensor norm, and then project the perturbed tensor
back to a suitable projective-norm ball. Unlike in the matrix case, we do not
have a singular-value soft-thresholding description that gives one canonical
projection working simultaneously for all target norms. Thus the tensor
candidate should be viewed as a norm-specific family of perturb-and-project
variants.

Since the privacy analysis is identical to the matrix case and follows from the
projective sensitivity bound discussed above, we focus only on the utility
question.

Let
\[
    E_q:=\operatorname{Sym}^q(\mathbb R^d),
    \qquad
    N_q:=\dim(E_q)=\binom{d+q-1}{q}=\Theta_q(d^q),
\]
and let
\[
    K_q:=\{T\in E_q:\normn{T}\le 1\}
\]
be the projective tensor unit ball. The relevant geometric conjecture is the
following.\smallskip

\begin{conjecture}[Random points in the projective tensor ball]
\label{conj:tensor-ppp}
\textit{Fix $q\ge 2$, and let $U$ be uniformly distributed in $K_q$. Then
\[
    \mathbb E_U\norm{U}
    \le
    C_q d^{1-q},
\]
where $C_q>0$ depends only on $q$.}
\end{conjecture}

Equivalently, one may formulate the same conjecture for cone measure on
$\partial K_q$. Indeed, if $U$ is uniformly distributed in $K_q$, then
\[
    U=S\Theta,
    \qquad
    S=\normn{U},
    \qquad
    \Theta=\frac{U}{\normn{U}},
\]
where $\Theta$ is distributed according to cone measure on $\partial K_q$ and
\[
    \mathbb P(S\le t)=t^{N_q},
    \qquad t\in[0,1].
\]
Conversely, if $\Theta$ has cone measure on $\partial K_q$ and $S$ is
independent of $\Theta$ with this distribution, then $S\Theta$ is uniformly
distributed in $K_q$. Since
\[
    \mathbb E S=\frac{N_q}{N_q+1},
\]
\cref{conj:tensor-ppp} is equivalent, up to an absolute constant factor, to
\[
    \mathbb E_{\Theta}\norm{\Theta}
    \le
    C_q d^{1-q}.
\]

We now explain why \cref{conj:tensor-ppp} gives the desired scale for
projective-Laplace perturbations. Let $Z\in E_q$ have density proportional to
\[
    \exp\left(-\frac{\normn{Z}}{\rho}\right).
\]
Writing
\[
    Z=R\Theta,
    \qquad
    R:=\normn{Z},
    \qquad
    \normn{\Theta}=1,
\]
the radial variable satisfies
\[
    R\sim \Gamma(N_q,\rho),
\]
and is independent of the angular part $\Theta$, which is distributed according
to cone measure on $\partial K_q$. Therefore
\[
    \mathbb E R=\rho N_q=O_q(\rho d^q).
\]
Assuming \cref{conj:tensor-ppp}, we obtain
\[
    \mathbb E\norm{Z}
    =
    \mathbb E R\cdot \mathbb E\norm{\Theta}
    \le
    O_q(\rho d^q)\cdot O_q(d^{1-q})
    =
    O_q(\rho d).
\]
Thus, for
\[
    \rho= \Theta\Paren{\frac{1}{\varepsilon n}},
\]
the conjecture gives
\[
    \mathbb E\norm{Z}
    \le
    O_q\left(\frac{d}{\varepsilon n}\right).
\]

The projective-norm scale is immediate from the same radial distribution:
\[
    \mathbb E\normn{Z}
    =
    \mathbb E R
    =
    O_q(\rho d^q)
    =
    O_q\left(\frac{d^q}{\varepsilon n}\right).
\]

The large-noise Frobenius scale follows from duality. Since the projective and
injective norms are dual,
\[
    \normf{Z}^2
    =
    \langle Z,Z\rangle
    \le
    \normn{Z}\norm{Z}.
\]
Hence
\[
    \mathbb E\normf{Z}
    \le
    \sqrt{\mathbb E\normn{Z}\cdot \mathbb E\norm{Z}}
    \le
    O_q\left(\rho d^{(q+1)/2}\right)
    =
    O_q\left(\frac{d^{(q+1)/2}}{\varepsilon n}\right).
\]

It remains to explain the middle term in the Frobenius guarantee. Let
\[
    \tau:=\normn{T}.
\]
After the perturbation step, project the noisy tensor onto a projective-norm
ball of radius comparable to $\tau$. In the injective target norm, since $T$ is
feasible for this projection, the resulting error $A$ satisfies
\[
    \norm{A}
    \le
    O_q\left(\frac{d}{\varepsilon n}\right),
\]
assuming \cref{conj:tensor-ppp}. On the other hand, both the projected tensor
and $T$ lie in a projective-norm ball of radius $O(\tau)$, and hence
\[
    \normn{A}\le O(\tau).
\]
Applying the same duality interpolation to $A$ gives
\[
    \normf{A}^2
    \le
    \normn{A}\norm{A}
    \le
    O_q\left(
        \tau\cdot \frac{d}{\varepsilon n}
    \right),
\]
and therefore
\[
    \normf{A}
    \le
    O_q\left(
        \left(\frac{d}{\varepsilon n}\right)^{1/2}
        \tau^{1/2}
    \right).
\]
This is precisely the middle Frobenius term.

Finally, the last term in each minimum comes from the small-signal regime:
outputting zero, or equivalently projecting onto the zero ball when the private
projective-norm estimate is below the noise threshold, gives error at most
\[
    \normn{T}=\tau
\]
in projective norm, and at most $\tau$ also in Frobenius and injective norm
because
\[
    \norm{T}\le \normf{T}\le \normn{T}.
\]

Consequently, assuming \cref{conj:tensor-ppp}, the same
projective-Laplace perturb-and-project strategy yields the following three
scales  with probability at least $0.9$
\[
    O_q\left(
        \min\left\{
            \frac{d^q}{\varepsilon n},
            \tau
        \right\}
    \right)
\]
in projective norm,
\[
    O_q\left(
        \min\left\{
            \frac{d^{(q+1)/2}}{\varepsilon n},
            \left(\frac{d}{\varepsilon n}\right)^{1/2}\tau^{1/2},
            \tau
        \right\}
    \right)
\]
in Frobenius norm, and
\[
    O_q\left(
        \min\left\{
            \frac{d}{\varepsilon n},
            \tau
        \right\}
    \right)
\]
in injective norm. These match the lower bounds in
\cref{thm:main-lower-bound-tensors}, up to constants depending only on $q$.

Finally, let us clarify the role of KLS conjecture\footnote{The KLS conjecture was recently proved
\cite{songzhang2026kls,bizeulklartaglehec2026kls}.} \cite{kls} in this picture. 
\cref{conj:tensor-ppp} is the main missing geometric input: it identifies the
expected scale of the injective norm of a random point in the projective tensor
ball,
\[
    \mathbb E_U\norm{U}\le O_q(d^{1-q}).
\]
This estimate alone is enough to obtain optimal utility for the
projective-Laplace perturb-and-project mechanism.

The KLS conjecture is relevant to a stronger, high-probability version of the
same statement. Indeed, the map
\[
    U\mapsto \norm{U}
\]
is Lipschitz with respect to the Frobenius norm, and KLS gives sharp
concentration for Lipschitz functions on convex bodies around their typical
values \cite{kls}. Thus KLS does not by itself identify the scale $d^{1-q}$; this is the
content of \cref{conj:tensor-ppp}. Rather, once this scale is known, KLS-type
concentration suggests that a random point in $K_q$ has injective norm
close to this scale with high probability. Consequently, the geometric
conjecture yields the optimality of the tensor perturb-and-project
mechanism, while KLS-type concentration would support near-optimal
high-probability utility guarantees for the same mechanism.
\section{Background}\label{section:background}
We introduce here background notions required in the paper.

\subsection{Differential privacy}\label{section:preliminaries-privacy}
In this section we introduce standard notions of differential privacy \cite{dwork2006calibrating}. Unless specified otherwise, we use the notion of adjacency defined below.

\begin{definition}[Differential privacy]\label{definition:differential-privacy}
	An algorithm $\cM:\cV\rightarrow\cO$ is said to be $(\eps, \delta)$-differentially private for $\eps, \delta >0$ if and only if, for every $S\subseteq \cO$ and every adjacent $u,v \in \cV$ we have 
	\begin{align*}
		\bbP \Brac{\cM(u)\in S}\leq e^\eps\cdot \bbP \Brac{\cM(v)\in S}+\delta\,.
	\end{align*}
    If $\delta = 0$, $\cM$ is called $\e$-differentially private.
\end{definition}

Differential privacy is closed under post-processing and composition.

\begin{lemma}[Post-processing]\label{lemma:differential-privacy-post-processing}
	If $\cM:\cV\rightarrow \cO$ is an $(\eps, \delta)$-differentially private algorithm and $\cM':\cO\rightarrow \cO'$ is any randomized function. Then the algorithm $\cM'\Paren{\cM(v)}$ is $(\eps, \delta)$-differentially private.
\end{lemma}

\begin{lemma}[Composition of private algorithms]\label{lemma:differential-privacy-composition}
	Let $\cM_1:\cV\rightarrow\cO_1\,, \cM_2:\cO_1\times \cV\rightarrow \cO_2\cup \Set{\bot}\,,\ldots\,, \cM_t:\cO_{t-1}\times \cV\rightarrow \cO_t\cup \Set{\bot}$ be algorithms. Furthermore, let $\cM$ denote the algorithm that proceeds as follows (with $\cO_0$ being empty): For $i=1\,\ldots, t$ compute $o_i=\cM_i(o_{i-1}, v)$. Finally, it outputs $o_t$.
	Suppose that:
	\begin{itemize}
		\item  $\cM_1$ is $(\eps_1,\delta_1)$-DP.
		\item  $\cM_i$ is $(\eps_i, \delta_i)$-DP with respect to neighboring datasets in the second argument) for all $i=\Set{2,\ldots, t}\,.$
	\end{itemize}
	Then $\cM$ is $\Paren{\sum_i \eps_i, \sum_i \delta_i}$-DP. 
\end{lemma}






\begin{lemma}[Pure DP packing lemma]\label{lem:packing-dp}
Let $\e\in (0,1]$, $\beta\in (0,1)$, $\alpha > 0$, $N, \ell\in \N$.
Let $\mathcal M$ be an $(\varepsilon,0)$-DP mechanism with output metric space
$(\Theta,\dist)$. Let $X_1,\dots,X_N$ be datasets such that for all
$i,j\in[N]$ the datasets $X_i$ and $X_j$ are $\ell$-adjacent.

Let $\theta_1,\dots,\theta_N\in\Theta$ be such that for all $i\neq j$, $\dist(\theta_i,\theta_j)\ \ge\ \alpha \,.$
If 
\[
N\ge \frac{e^{\varepsilon \ell}}{1-\beta}\,,
\]
then there exists $i^*\in[N]$ such that 
\[
\Pr\Brac{\dist(\mathcal M(X_{i^*}),\theta_{i^*})\ge \frac\alpha 4} \ge \beta\,.
\]
\end{lemma}

\begin{proof}
For each $i\in[N]$, let
\[
G_i \ :=\ \{\theta\in\Theta:\ \dist(\theta,\theta_i)<\alpha/4\}.
\]
The sets $G_i$ are pairwise disjoint since $d(\theta_i,\theta_j)\ge \alpha$.
Define $p_i := \Pr(\mathcal M(X_i)\in G_i)$.

Consider arbitrary $i,j\in[N]$. Since $X_i$ and $X_j$ are $\ell$-adjacent, for each
(Borel measurable) $S\subseteq \Theta$,
\[
\Pr(\mathcal M(X_j)\in S)\ \ge\ e^{-\varepsilon \ell}\Pr(\mathcal M(X_i)\in S).
\]
Using this with $S=G_i$ and summing over $i$ gives
\[
1 \ge \Pr(\bigcup_{i=1}^N\Set{\mathcal M(X_j)\in G_i}) = \sum_{i=1}^N \Pr(\mathcal M(X_j)\in G_i)
 \ge e^{-\varepsilon \ell}\sum_{i=1}^N \Pr(\mathcal M(X_i)\in G_i)
 = e^{-\varepsilon \ell}\sum_{i=1}^N p_i,
\]
where we used disjointness of the $G_i$.
Hence $\sum_{i=1}^N p_i \le e^{\varepsilon \ell}$, so there exists $i^\star$ with
$p_{i^\star}\le e^{\varepsilon \ell}/N$. For this $i^\star$,
\[
\Pr\Paren{\dist(\mathcal M(X_{i^\star}),\theta_{i^\star})\ge \alpha/4}
= 1-\Pr\Paren{\mathcal M(X_{i^\star})\in G_{i^\star}}
\ =\ 1-p_{i^\star}
\ \ge\ 1-\frac{e^{\varepsilon \ell}}{N} \ge 1-(1-\beta) \ge \beta\,.
\]
\end{proof}

\subsection{Concentration Bounds}\label{section:concentration-bounds}

\begin{lemma}[Chi-Squared Upper Tail Bound \cite{laurent-massart-chi-squared}]\label{lem:chi-squared-tail-bound}
    Let $X \sim \chi_k^2$. For all $t>0$, we have
    \[
        \mathbb P[k-X \ge 2\sqrt{kt}] \le \exp(-t)
    \]
\end{lemma}

\begin{lemma}[Spectral Norm Bound on Gaussian Matrix (Corollary 7.3.2 from \cite{vershynin-hdp})]\label{lem:gaussian-matrix-spectral-norm}
    Let $A$ be an $m \times n$ matrix with independent entries drawn from $\mathcal N(0,1)$. Then for any $t \ge 0$ we have
    \[
        \mathbb P\left[[\normop{A} \ge \sqrt{m} + \sqrt{n} + t\right] \le 2 \exp(-ct^2)
    \]
\end{lemma}

\begin{lemma}[Bernstein Inequality, see Lemma 2.9.5 of \cite{vershynin-hdp}]\label{lem:bernstein}
    Let $Z_1,...,Z_N$ be i.i.d. random variables supported on $\{0,1\}$. Let $S := \sum_{i \in [N]} S_i$ and $\mu = \mathbb E[S]$, and let $V := \text{Var}(S)$. Then for any $t>0$,
    \[
        \mathbb P[S-\mu \ge t] \le \exp\left(-\frac{t^2}{2(V + \frac{t}{3})}\right)
    \]
    while analogously
    \[
        \mathbb P[\mu - S \ge t] \le \exp\left(-\frac{t^2}{2(V+\frac{t}{3})}\right)
    \]
\end{lemma}

\begin{lemma}[Injective norm of Gaussian tensor]\label{lem:gaussian-tensor-injective-norm}
    Let $Z \in \mathbb R^{k \times d^{q-1}} = \mathbb R^{k \times m \times ... \times m}$ have i.i.d. Gaussian $\mathcal N(0,1)$ entries. Then for all $q$ and $m \le k$:
    \[
        \mathbb E[\norm{Z}] \le C_q \sqrt k
    \]
    for some $C_q$ that depends only on $q$. In particular, since injective tensor norm is $1$-Lipschitz with respect to tensor Frobenius norm, sub-Gaussian tails imply the Bernstein-ike concentration
    \[
        \mathbb P\big[\norm{Z} \ge \mathbb E[\norm Z] + t\big] \le \exp\left(-\frac{t^2}{2}\right)
    \]
\end{lemma}

\begin{proof}
    Let $\Delta = \frac{1}{2q}$. Let $N_1 \subseteq \mathbb S^{n-1}$ be an $\varepsilon$-net, and for $r \in \{2,...,q\}$ let $N_r \subseteq \mathbb S^{m-1}$ also be $\Delta$-nets. We may choose them so that
    \[
        \abs{N_1} \le (1+2/\Delta)^k \qquad \abs{N_r} \le (1+2/\Delta)^m
    \]
    and so
    \[
        \abs{N_1} \prod_{r=2}^q \abs{N_r} \le (1+2/\Delta)^{k+(q-1)m} \le (1+4q)^{qk}
    \]
    since $m \le k$. Now we see that for any $x, y_2,...,y_q$, by multilinearity we can choose respective nearby net points $x', y_2', ..., y_q'$ so that
    \[
        \abs{Z(x, y_2,...,y_q)} \le \abs{Z(x', y_2', ..., y_q'} + q \Delta \norm{Z}
    \]
    Therefore
    \[
        \norm{Z} \le q \Delta \norm{Z} + \sup_{\substack{x \in N_1 \\ y_r \in N_r}} \abs{Z(x, y_2,...,y_q)}
    \]

    Remember that we chose $\Delta$ so that $\Delta q = \frac{1}{2}$; thus
    \[
        \norm{Z} \le 2 \sup_{\substack{x \in N_1 \\ y_r \in N_r}} \abs{Z(x, y_2,...,y_q)}
    \]

    But for any fixed net tuple $(x, y_2, ..., y_q)$ we have $Z(x, y_2, ..., y_q) \sim \mathcal N(0, 1)$. So we upper bound this expectation by a union bound and using using our upper bound on the number of tuples given above:
    \begin{align*}
        \mathbb E[\sup_{\substack{x \in N_1 \\ y_r \in N_r}} \abs{Z(x, y_2,...,y_q)}] &\le \sqrt{2 \log\left(2 \abs{N_1} \prod{r=2}^q \abs{N_r}\right)} \\
        &\le \sqrt{2qk \log (1+4q) + 2 \log 2} \\
        &\le \sqrt{k} \cdot \sqrt{2q \log (1+q) + \log 2} \\
        &=: C_q \sqrt{k}
    \end{align*}
\end{proof}

\subsection{Packing}\label{section:packing}

\begin{lemma}\label{lem:packing-cov-matrices}
    There is a $c>0$ such that, for any $d > 1$ and $\Delta \in (0, 1/2)$, there exists a set $\cV$ of $d$-dimensional unit vectors with the following properties
    \begin{enumerate}
        \item For all $u,v \in \cV$, $\|u-v\|_2 \ge \Delta$,
        \item For all $u,v \in \cV$, $\|uu^\top - vv^\top\| \ge \Delta$,
        \item $|\cV| \ge \frac{1}{2} \Paren{2\Delta}^{1-d}$.
    \end{enumerate}
\end{lemma}

\begin{proof}
    Suppose that for some unit vectors $u,v \in \R^d$, $\norm{u-v}_2 \ge \Delta$ and $\norm{u+v}_2 \ge \Delta$. Then for any such $u,v$, let $c = \langle u,v\rangle$ so that
    \[
        \norm{u-v}_2^2 = 2-2c \text{ and } \norm{u+v}_2^2 = 2+2c
    \]
    By assumption, we get
    \[
        \abs{c} \le 1 - \frac{\Delta^2}{2}\,,
    \]
    Thus
    \begin{align*}
        \norm{uu^\top - vv^\top}^2 &\ge  \iprod{u,u}^2-\langle u,v\rangle^2 \\
        &= 1-c^2 \\
        &\ge 1-(1-\Delta^2/2)^2\\
         &\ge \Delta^2 - \Delta^4/4\\
        &\ge \frac{\Delta^2}{2} \text{ (because $\Delta \le 1/2$)}
    \end{align*}

    Now we will construct the desired packing. It is well-known \cite{covering-number-of-ball} that the unit sphere admits a $\Delta$-packing of size $(1/\Delta)^{d-1}$. We start with a $2\Delta$-packing $\cV'$ of size at least $(2\Delta)^{1-d}$. Call a pair $(u,v)$ of points "opposing" if $\norm{u+v}_2 < \Delta$, and note that every point in $\cV'$ has at most one opposing point. Thus, we obtain $\cV$ by removing one of each opposing pair from $\cV'$. We see now that $\cV$ is clearly a projective-space packing, and that $\abs{\cV} \ge \frac{1}{2} \abs{\cV'}$, completing the argument. \walt{Fixed, I also fixed the arguments where it was used.}
\end{proof}

\subsection{Nuclear Laplace Mechanism}
\begin{theorem}\label{thm:nuclear-mechanism-norm-bound}
Let $d\in\mathbb{N}$ and $\rho>0$. Let
$Z\in\mathbb{R}^{d\times d}$ have density, with respect to
Lebesgue measure, proportional to
\[
\exp\left(-\frac{\normn{Z}}{\rho}\right).
\]
There exists an absolute constant $C>0$ such that, with probability
at least $1-e^{-d}$, simultaneously for every $p\in[1,\infty]$,
\[
\normsp{Z}\leq C\rho d^{1+1/p}.
\]
\end{theorem}

\begin{proof}
By scaling, it suffices to consider $\rho=1$.
For $d=1$, the claim follows from the ordinary Laplace tail bound.
Hence assume $d\geq2$.

For each integer $k\geq1$, define
\[
F_k(s_1,\ldots,s_k)
:=
\exp\left(-\sum_{i=1}^k s_i\right)
\prod_{1\leq i<j\leq k}|s_i^2-s_j^2|,
\qquad
I_k:=\int_{[0,\infty)^k}F_k(s)\,ds.
\]
The SVD change of variables, as in Lemma~4.3
of~\cite{d2026purely}, shows that the randomly labelled singular
values $(s_1,\ldots,s_d)$ of $Z$ have density $F_d/I_d$.

We first lower-bound $I_d/I_{d-1}$.
For every $a\in\mathbb{R}$,
\[
\int_0^1\log|u-a|\,du\geq-1-\log2.
\]
Indeed, for $a\in[0,1]$, the integral equals
\[
a\log a+(1-a)\log(1-a)-1,
\]
whose minimum is $-1-\log2$; for $a\notin[0,1]$, the integral
is at least $-1$.
Rescaling therefore gives
\[
\frac1d\int_0^d\log|x-a|\,dx
\geq\log d-1-\log2.
\]

Fix $y=(y_1,\ldots,y_{d-1})\in[0,\infty)^{d-1}$ and set
\[
m:=2d-2,
\qquad
Q_y(x):=\prod_{j=1}^{d-1}(x-y_j)(x+y_j).
\]
Applying the preceding inequality to the $m$ real roots of $Q_y$
and then applying Jensen's inequality yields
\[
\begin{aligned}
\frac1d\int_0^d|Q_y(x)|\,dx
&\geq
\exp\left(\frac1d\int_0^d\log|Q_y(x)|\,dx\right)\\
&\geq
\left(\frac{d}{2e}\right)^m.
\end{aligned}
\]
Consequently,
\[
\int_0^\infty e^{-x}|Q_y(x)|\,dx
\geq
e^{-d}d\left(\frac{d}{2e}\right)^m.
\]
Integrating this inequality against $F_{d-1}(y)\,dy$ gives
\[
I_d
\geq
e^{-d}d\left(\frac{d}{2e}\right)^m I_{d-1}.
\]

We now bound the largest singular value.
By symmetry, for every $t\geq0$,
\[
\begin{aligned}
\Pr\left(\max_i s_i\geq t\right)
&=
\frac{d}{I_d}
\int_t^\infty e^{-x}
\int_{[0,x]^{d-1}}
F_{d-1}(y)
\prod_{j=1}^{d-1}(x^2-y_j^2)\,dy\,dx\\
&\leq
\frac{dI_{d-1}}{I_d}
\int_t^\infty e^{-x}x^m\,dx\\
&\leq
e^d\left(\frac{2e}{d}\right)^m
\int_t^\infty e^{-x}x^m\,dx.
\end{aligned}
\]
Here the first equality partitions according to which singular
value is largest; ties have probability zero.

Furthermore,
\[
\int_t^\infty e^{-x}x^m\,dx
\leq
e^{-t/2}\int_0^\infty e^{-x/2}x^m\,dx
=
e^{-t/2}2^{m+1}m!.
\]
Since $m=2d-2$ and $m!\leq(2d)^m$, it follows that
\[
\begin{aligned}
\Pr\left(\max_i s_i\geq t\right)
&\leq
2e^{d-t/2}\left(\frac{4e}{d}\right)^m m!\\
&\leq
2e^{d-t/2}(8e)^m\\
&\leq
2e^{8d-t/2},
\end{aligned}
\]
where the last inequality uses $m\leq2d$ and
$1+2\log(8e)<8$.
Taking $t=20d$ gives
\[
\Pr\left(\norm{Z}\geq20d\right)
\leq2e^{-2d}\leq e^{-d}.
\]

On the complementary event, simultaneously for every
$p\in[1,\infty]$,
\[
\normsp{Z}\leq d^{1/p}\norm{Z}\leq20d^{1+1/p},
\]
with the convention $d^{1/\infty}=1$.
Restoring $\rho$ proves the theorem.
\end{proof}
\subsection{Useful Facts about Tensors}

\begin{theorem}[Injective-tensor vs spectral-norm separation inequality]\label{thm:injective-spectral-inequality}
    Let $u, v \in \mathbb S^{d-1}$. Then
    \[
        \norm{u^{\otimes k} - v^{\otimes k}} \ge \normop{u u ^\top - v v^\top}
    \]
\end{theorem}
\begin{proof}
    Let $c = \langle u, v \rangle$. We can lower bound the injective tensor norm by starting from its definition and restricting $T$ to take the form $z_1 \otimes z_2 \otimes u^{\otimes (k-2)}$ for some $z_1, z_2 \in \mathbb S^{d-1}$. Thus we get
    \begin{align*}
        \norm{u^{\otimes k} - v^{\otimes k}} &\ge \sup_{z_1, z_2 \in \mathbb S^{d-1}} \abs{\langle u, z_1\rangle \langle u, z_2 \rangle - c^{k-2} \langle v, z_2 \rangle \langle v, z_2 \rangle} \\
        &= \normop{uu^\top - c^{k-2} vv^\top} \\
        &\ge \norm{(uu^\top - c^{k-2} v v^\top) u}_2 \\
        &= \norm{u - c^{k-1} v}_2\\
        &= \sqrt{1 + 2c^k + c^{2k - 2}} \\
        &= \sqrt{1-c^2 + c^2(1-c^{k-2})^2} \\
        &\ge \sqrt{1-c^2} \\
        &= \normop{uu^\top - vv^\top}
    \end{align*}
\end{proof}


\end{document}